\documentclass[10pt,twocolumn,letterpaper]{article}
\usepackage[T1]{fontenc}
\usepackage[pagenumbers]{cvpr}
\usepackage{caption}
\usepackage{amsmath,amssymb,booktabs,array,graphicx}
\usepackage{xcolor,colortbl,tabularx}
\definecolor{palerow}{HTML}{E9F3F6}
\usepackage{xurl}
\AtBeginDocument{\hfuzz=0.1pt\vfuzz=0.1pt}
\usepackage{placeins}
\definecolor{linkblue}{rgb}{0.21,0.49,0.74}
\usepackage[pagebackref,breaklinks,colorlinks,allcolors=linkblue,bookmarksnumbered=true,pdftitle={SIRA: Visibility-Coupled Memory for Grounded Reasoning in Long-Term Indoor Video},pdfauthor={Hongyi Luo, Qing Cheng, Yanfeng Zhang, Lu Liu, Daniel Cremers, Liqiu Meng}]{hyperref}
\def\confName{}
\def\confYear{}
\title{\vspace{-30pt}SIRA: Visibility-Coupled Memory for Grounded Reasoning\\in Long-Term Indoor Video}
\author{Hongyi Luo\textsuperscript{1}\quad Qing Cheng\textsuperscript{1,2}\quad Yanfeng Zhang\textsuperscript{3}\quad Lu Liu\textsuperscript{3}\quad Daniel Cremers\textsuperscript{1,2}\quad Liqiu Meng\textsuperscript{1}\\[2pt]
\textsuperscript{1}TU München\quad \textsuperscript{2}MCML\quad \textsuperscript{3}Huawei Hilbert Research Center\\[1pt]
{\tt\small \{hongyi.luo, qing.cheng, cremers, liqiu.meng\}@tum.de\quad \{zhangyanfeng8, luliu1\}@huawei.com}}
\usepackage{capt-of}
\begin{document}
\twocolumn[{
  \renewcommand{\twocolumn}[1][]{#1}
  \maketitle
  \vspace{-24pt}
  \begin{minipage}{\textwidth}
    \centering
    \includegraphics[width=0.985\textwidth]{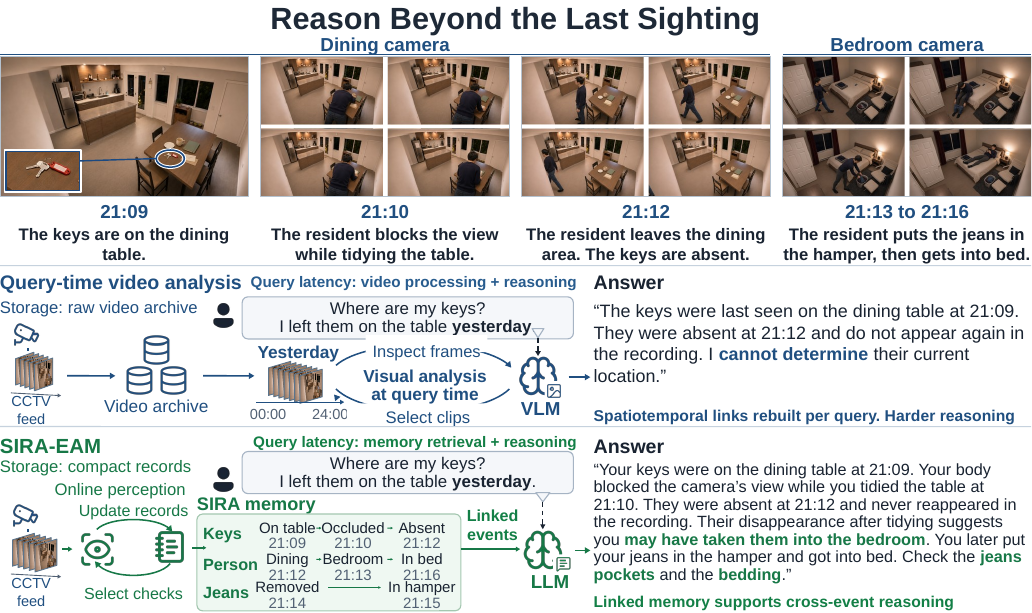}
    \captionof{figure}{Query-time video replay versus online \mbox{SIRA-EAM} memory. Replay stops at the last sighting of the keys. SIRA-EAM's state and coverage ledgers log the 21:10 occlusion, link it to the resident's later path, and name where to look.}
    \label{fig:teaser}
  \end{minipage}
  \vspace{0.55em}
}]
\begingroup
\renewcommand{\thefootnote}{}
\footnotetext{Code, benchmark annotations, and the SIRA-Worlds dataset will be released upon acceptance.}
\endgroup
\begin{abstract}
Re-scanning raw footage from long-term fixed indoor cameras costs privacy, storage, and latency, whereas online memory supports later reasoning without retaining video. Existing memory systems record what was seen but not when cameras were watching, so they can neither certify absence nor reason across unrecorded gaps. We introduce \textbf{SIRA}, State-Indexed Reasoning with Absence, and its visibility-coupled Event-Aware Memory \mbox{\textbf{SIRA-EAM}}. Single-pass captions update a deterministic versioned object ledger coupled with camera coverage records in 48\,s of post-caption CPU indexing on four-day streams without LLM graph construction. Sightings extend state histories, and qualified non-observations yield scoped absence certificates while separating occlusion from downtime. Cue-scored path hypotheses infer off-camera locations under strict causal cutoffs. SIRA-Bench pairs 3,400 evidence-audited multi-day queries with four-stage error attribution. SIRA-Worlds synthesizes configurable 360-day frame histories with complete visible and blind-spot truth. On CASTLE, EgoLife, and \mbox{SIRA-Worlds}, \mbox{SIRA-EAM} leads four shared-caption baselines and video-native M3-Agent by over 31 points at 39.0\%, 38.2\%, and 59.0\% grounded accuracy. Valid evidence supports 80\%--93\% of its correct answers. Memory-only baselines score 0.0\% grounded absence, whereas \mbox{SIRA-EAM} reaches 53.3\%--75.7\% and outperforms 6-round, 60-frame Unlimited re-look on real streams.
\end{abstract}

\section{Introduction}
\label{sec:intro}

Fixed indoor cameras running for months record daily routines, rare events, and static spans. Re-scanning raw multi-camera footage per query~\cite{yang2025egolife} raises privacy risks and hits storage and latency limits. An ideal system updates persistent memory online as video arrives, answering later queries without clip replay or log scans. In Figure~\ref{fig:teaser}, keys on a table at 21:09 vanish behind a 21:10 occlusion, leaving the table empty at 21:12. At 21:13--21:16, the resident tosses jeans into a bedroom hamper. Tracing vanished items requires linking state chains across rooms and blind spots. Without coverage records, empty retrieval conflates true absence, downtime, occlusion, and missed detections. A memory can certify absence over a queried window only if it also records where and when the cameras could see.

Existing benchmarks and memory systems leave three gaps. First, video benchmarks assume query-time clip access or score answers without checking coverage~\cite{mangalam2023egoschema,chandrasegaran2024hourvideo,fu2025videomme,niu2025ovobench,xiao2024nextgqa,wang2026evidence,benami2026herbench}. Memory systems likewise keep no coverage record, so a retrieval miss reads as ``no'' even during downtime~\cite{anwar2024remembrbuildingreasoninglonghorizon,xu2025amem,rasmussen2025zep,long2025m3agent,yeo2026worldmm}. Second, streaming models pool single-feed tokens~\cite{chen2024videollmonline,song2024moviechat,he2024malmm,zhang2025flashvstream,qian2025dispider,zeng2025streamforest,azad2026streamready}. Long-horizon systems instead revisit raw frames~\cite{yang2025egolife,yeo2026worldmm,chen2026em2mem} or use flat logs, frequency votes, and serial LLM updates that override states~\cite{anwar2024remembrbuildingreasoninglonghorizon,xu2025amem,rasmussen2025zep,long2025m3agent}. Third, real captures lack blind-spot ground truth~\cite{grauman2022ego4d,rossetto2025castle}, while simulators omit rendered multi-month schedules with downtime~\cite{deitke2022procthor,raistrick2024infinigen,yang2024holodeck,park2023generative,zhang2026worldlines}.

To close these gaps, we introduce \textbf{SIRA}, turning indoor video memory from loose captions into a visibility-coupled state record. In Section~\ref{sec:method}, \mbox{\textbf{SIRA-EAM}} updates versioned object states and camera coverage deterministically from single-pass captions. Every answer cites records verifiable against the source, and binding state changes to visible coverage yields scoped absence certificates under causal cutoffs. Because surface answer matching hides unsupported guesses, Section~\ref{sec:benchmark} introduces \mbox{\textbf{SIRA-Bench}} to audit 3,400 multi-day queries across CASTLE~\cite{rossetto2025castle}, zone-indexed EgoLife~\cite{yang2025egolife}, and \mbox{SIRA-Worlds} with four-stage attribution. Because real captures face privacy barriers and leave downtime unannotated, Section~\ref{sec:generation} introduces \mbox{\textbf{SIRA-Worlds}}, a configurable simulator and 360-day dataset with visible and blind-spot truth.

\noindent\textbf{Our contributions are threefold:}
\begin{itemize}
  \item \textbf{SIRA-EAM: Visibility-coupled persistent memory.} Coupling versioned object states with camera coverage yields scoped, graded absence certificates without video replay. SIRA-EAM leads all memory-only baselines across three datasets, beats WorldMM on unmodified EgoLifeQA, and tops 60-frame Unlimited re-look on real-stream grounded absence at 68.7\% versus 21.3\% and 53.3\% versus 30.7\%. Zero-LLM CPU updates index CASTLE in 48\,s while avoiding 24--42\,h of LLM graph construction.
  \item \textbf{SIRA-Bench: Evidence-audited multi-day diagnosis.} Beyond routine and factual recall, \mbox{SIRA-Bench} audits 3,400 queries on multi-room blind-spot tracking, absence, and deceptive false-premise traps. Evaluating five memory baselines exposes two pervasive failures masked by surface accuracy. Systems default to ``no'' on empty retrieval, inflating ungrounded absence to 81.3\% yet scoring 0.0\% grounded absence. Broken state links, retrieval misses, and unverified premises further limit CASTLE grounded accuracy to 3.0\%--7.0\%.
  \item \textbf{SIRA-Worlds: Photorealistic simulator and multi-month dataset.} Our generalizable pipeline renders 360 days and 7,200 events with exact truth for every interval, including those no camera saw. Researchers customize layouts, lighting atmospheres, residents, and objects without privacy or labeling barriers. Contrastive Atmosphere Grounding improves continuity while raising setting recognition from 56.9\% to 95.0\% with 94.9\% human preference.
\end{itemize}

\section{Related Work}
\label{sec:related}

\noindent\textbf{Long-term visual memory.}
Offline benchmarks test stored clips~\cite{mangalam2023egoschema,chandrasegaran2024hourvideo,fu2025videomme}, home captures span days~\cite{yang2025egolife,rossetto2025castle}, and online suites query sub-hour feeds~\cite{niu2025ovobench}. On single feeds, streaming models compress tokens, split perception from reaction, or schedule replies~\cite{chen2024videollmonline,zhang2025flashvstream,song2024moviechat,he2024malmm,qian2025dispider,azad2026streamready,zeng2025streamforest}. Across days, AMEGO omits untouched background objects~\cite{goletto2024amego}, and ReMEmbR stores flat chunks without state chains~\cite{anwar2024remembrbuildingreasoninglonghorizon}. M3-Agent links faces and voices into a graph whose frequency voting outvotes one-off changes~\cite{long2025m3agent}, while WorldMM and EM$^2$Mem build multiscale memories~\cite{yeo2026worldmm,chen2026em2mem}. A-MEM rewrites notes in place, and Graphiti dates when a fact held rather than when a camera was watching~\cite{xu2025amem,rasmussen2025zep}. None records camera coverage, and most either fetch query-time keyframes or spend hours on LLM indexing. On EgoLifeQA, EM$^2$Mem drops from 66.0\% with three keyframes to 63.2\% without them~\cite{chen2026em2mem}, matching text-only WorldMM at 63.4\%~\cite{yeo2026worldmm}. Diagnostic suites test retrieval versus fusion~\cite{benami2026herbench}, spatial scaffolds~\cite{liao2026spamem}, or text trajectories~\cite{zhang2026worldlines}, yet none combines no-replay QA with indexing latency, four-stage attribution, and coverage certificates.

\noindent\textbf{Evidence and absence.}
Grounded QA verifies cited support~\cite{xiao2024nextgqa,wang2026evidence,thorne-etal-2018-fever}, and abstention suites test unanswerable queries~\cite{li2023pope,wang2024videohallucer,guo2024unkvqa,wu2026abstain}. Interval-wide absence also depends on camera visibility. Prior work models local occlusion and searched areas~\cite{wu2026scenediff,su2026vlnnf}, distractors~\cite{yang2021visual}, free space~\cite{price2022inferring}, concept polarity~\cite{chen2026polarmem}, or searched clips~\cite{eltahir2026videoatlas}. These formulations echo partial database completeness~\cite{razniewski2024completeness}. Unlike prior methods, \mbox{SIRA-EAM} retains qualified non-observations across days to certify coverage over deduplicated intervals.

\noindent\textbf{Controllable indoor histories.}
Indoor 3D generators omit multi-week histories~\cite{deitke2022procthor,raistrick2024infinigen,yang2024holodeck}, and generative agents lack consistent views~\cite{park2023generative}. Short-clip suites target isolated events without cross-day audits~\cite{li2026pistachio,schneider2026omnifall,chen2023reimagen,jeong2025culturetrip}. Our \mbox{SIRA-Worlds} pipeline combines Contrastive Atmosphere Grounding, deterministic scripts, and contract checks to separate world truth, scheduled gaps, and visual facts, as compared in Appendix~F.

\noindent\textbf{From memory to unobserved events.}
Visual abduction, defeasible inference~\cite{hessel2022sherlock,chinchure2025blackswan,rudinger2020defeasible}, interleaved retrieval~\cite{trivedi2023ircot}, and probabilistic marginalization~\cite{feng2025bird} reason over incomplete cues. Spatial memories instead stack floor-plan masks~\cite{datta2022emqa} or query flat logs~\cite{anwar2024remembrbuildingreasoninglonghorizon}. Unlike open guessing, \mbox{SIRA-EAM} in Section~\ref{sec:inference} nominates paths from pre-cutoff sightings, computes normalized weights via frozen tables, and revises hypotheses upon re-sighting.

\section{SIRA-Bench}
\label{sec:benchmark}

SIRA-Bench couples long-term indoor video QA with strict evidence verification. It audits cited claims against source video or world truth to localize perception, storage, retrieval, and reasoning errors.

\subsection{Task}
\label{sec:task}

Starting from $M_0=\varnothing$, a system receives ordered video and speech observations $x_1,\ldots,x_{N_{\mathrm{obs}}}$ and updates persistent memory $M_t$ online without retaining video:
\begin{equation}
M_t = \mathcal U_{\mathrm{mem}}(M_{t-1},x_t), \qquad t=1,\ldots,N_{\mathrm{obs}}.
\label{eq:memory-task}
\end{equation}
Queries stay hidden until ingestion ends, so $\mathcal U_{\mathrm{mem}}$ builds memory query-agnostically. At readout, $R(M_{N_{\mathrm{obs}}},q)$ outputs an answer $\hat a_q$, cited records, and a rationale from $M_{N_{\mathrm{obs}}}$ per Appendix~A.

\subsection{Datasets and Questions}
\label{sec:data}\label{sec:questions}

Beyond factual queries, \mbox{SIRA-Bench} pairs deceptive presupposition traps with neutral controls sharing identical evidence~\cite{hu-etal-2023-wont}. For instance, it asks ``Where did the laptop at home go?'' when it stayed at work. Across 36 probes in Appendix~A.7, loaded phrasing raises false-premise acceptance from 13.9\% to 38.9\%, whereas premise checks cut it to 19.4\%.

Queries span four-day, five-camera CASTLE~\cite{rossetto2025castle} and days~2--6 of EgoLife~\cite{yang2025egolife} across four zones and 252 active camera-hours. They also cover 360-day \mbox{SIRA-Worlds} histories from Section~\ref{sec:generation}, grouped into four categories in Table~\ref{tab:question-stats}.

Annotators first write and verify 400 Core items against raw frames or world scripts to set reference answers and evidence windows. Guided by these exemplars, GPT-6 Astra proposes candidate Extended items from captions and transcripts. Unique-answer filtering and manual review across 14 subtypes retain 3,000 Extended items in Appendix~A.8.

\begin{table}[t]
\centering
\footnotesize
\caption{SIRA-Bench stream scale and Core\,/\,Extended counts across 400 Core and 3,000 Extended queries.}
\label{tab:question-stats}
\setlength{\tabcolsep}{3.5pt}
\renewcommand{\arraystretch}{1.02}
\begin{tabularx}{\linewidth}{@{}>{\raggedright\arraybackslash}Xccc@{}}
\toprule
Category \& example query & CASTLE & EgoLife & \mbox{SIRA-Worlds} \\
{\scriptsize Stream horizon \& volume} & {\scriptsize 4\,d, 238\,h} & {\scriptsize 5\,d, 252\,h} & {\scriptsize 360\,d, 10.8k fr.} \\
\midrule
\textbf{Facts \& relations}\newline{\scriptsize\emph{How did the keys reach the bedroom?}} & 35\,/\,125 & 35\,/\,125 & 55\,/\,500 \\
\textbf{Routines \& exceptions}\newline{\scriptsize\emph{Which day was dinner later than usual?}} & 10\,/\,125 & 10\,/\,125 & 35\,/\,500 \\
\textbf{Absence verification}\newline{\scriptsize\emph{Was the vase on the table all day?}} & 25\,/\,125 & 25\,/\,125 & 55\,/\,500 \\
\textbf{Answerability (Premise)}\newline{\scriptsize\emph{Who brought the dog into the room?}} & 30\,/\,125 & 30\,/\,125 & 55\,/\,500 \\
\midrule
\textbf{Total} & 100\,/\,500 & 100\,/\,500 & 200\,/\,2,000 \\
\bottomrule
\end{tabularx}
\end{table}

\begin{figure*}[t]
\centering
\includegraphics[width=\linewidth]{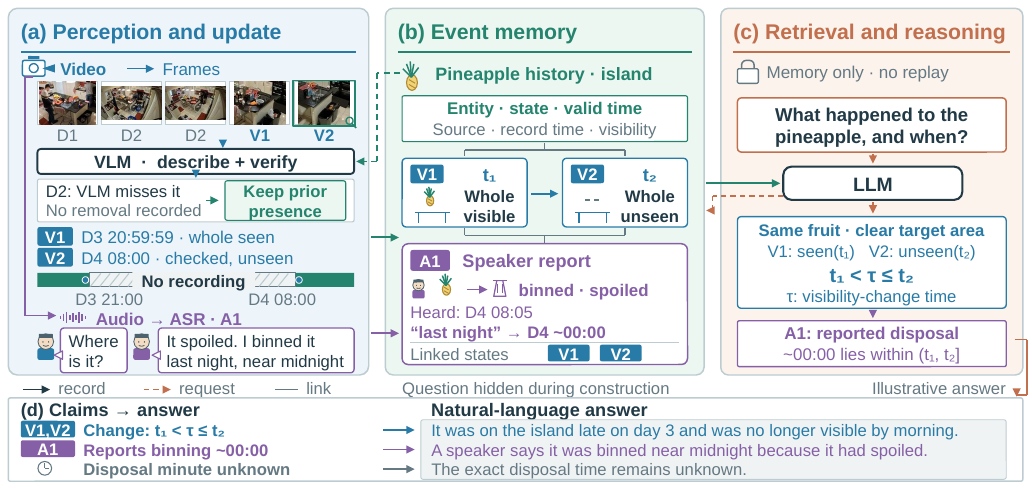}
\caption{SIRA-EAM on one pineapple across Days~D1--D4. (a) A vision-language model (VLM) logs views and coverage, and a single miss keeps presence. (b) Views V1, V2, and speech A1 join one versioned chain. (c) V1 and V2 bound the change to $t_1<\tau\le t_2$ around A1. (d) Answers cite source records. Frames in (a) are from CASTLE~\cite{rossetto2025castle}.}
\label{fig:eam-overview}\label{fig:eam-example}
\end{figure*}

\subsection{Evaluation}
\label{sec:evaluation}

For scored queries $\mathcal Q$ without controls, numeric tolerances and an LLM judge assign $c_q\in\{0,1\}$ and score failures as 0. Answer accuracy is $\mathrm{Acc}(\mathcal Q)=|\mathcal Q|^{-1}\sum_{q\in\mathcal Q}c_q$. Deterministic source checks and content review set $g_q=1$ when cited entities, times, locations, and facts hold, defining GroundedAcc, abbreviated GAcc~\cite{xiao2024nextgqa,thorne-etal-2018-fever}:
\begin{equation}
s_q = c_q g_q,\qquad
\mathrm{GroundedAcc}(\mathcal Q) = \frac{1}{|\mathcal Q|}\sum_{q\in\mathcal Q}s_q.
\label{eq:grounded-accuracy}
\end{equation}
For example, on dishwashing duration, answering 45 minutes within the 40--76 minute reference span gives $c_q=1$. Yet it scores $g_q=0$ and $s_q=0$ if its 12 cited clips total only 9 minutes 4 seconds without valid aggregation. Table~\ref{tab:main-results} pairs Acc.\ with GAcc over $|\mathcal Q|$, while positive controls are audited separately. Three blind annotators re-judged 120 sampled answers from \mbox{SIRA-EAM} and WorldMM. Their majority vote matched automated verdicts on 91.7\% of correctness and 88.3\% of evidence decisions per Appendix~D.9.

Absence queries further require recorded coverage. For camera-day $k$, let $\Omega_{q,k}$ be queried recording intervals minus downtime, and $\Gamma_{q,k}$ be verified evidence intervals. Measuring union duration $\mu(\cdot)$ in seconds avoids double-counting overlaps:
\begin{equation}
\rho_q=
\frac{\sum_k\mu(\Gamma_{q,k}\cap \Omega_{q,k})}
     {\sum_k\mu(\Omega_{q,k})},
\label{eq:coverage-ratio}
\end{equation}
when the denominator is positive, and $\rho_q=0$ otherwise. On the Absence queries of Table~\ref{tab:question-stats}, grounded absence accuracy GAbs averages $s_q^{\mathrm{abs}}=c_q\mathbf{1}[\rho_q\ge 0.5]$ and replaces $s_q$ in GAcc. Baselines receive credit for every record in their answering input, cited or not, via deterministic interval unions per Appendices~B and~D.

Rationales score 0--10 across five 0--2 criteria for identity, anchors, gaps, state progression, and certainty, resetting to 0 on any verified falsehood. Outside blind spots, attribution locates the earliest failure in \emph{Perception}, \emph{Storage}, \emph{Retrieval}, or \emph{Reasoning} per Section~\ref{sec:diagnostics} and Appendix~D.10.

\section{SIRA-EAM: Visibility-Coupled Memory}\label{sec:method}

Absence is not a direct percept in partially observed indoor spaces. Conventional visual memories nonetheless assume a closed world and equate empty retrieval with non-occurrence. SIRA-EAM resolves this ambiguity through \emph{dual-ledger coupling}, where an online camera coverage ledger decides what each miss in the versioned object state ledger means. Occluded or unrecorded misses carry zero weight, whereas misses under unbroken coverage question the captioner. Misses retire resident items only after a gap or removal cue per Appendices~G and~G.7. In Figure~\ref{fig:eam-overview}, evening view V1 logs a pineapple on the island and morning view V2 confirms an empty surface after an overnight gap. Audio report A1 then records spoken overnight disposal inside the $(t_1,t_2]$ window that V1 and V2 bound.

\subsection{Visibility-Conditioned Memory Construction}\label{sec:representation}

To separate true absence from blind spots, each record $m_i$ pairs extracted content with capture time $t_i^{\mathrm{rec}}$, valid interval $T_i$, camera ID, modality, and target visibility. Visual streams anchor spatial states, while speech transcripts attach asynchronous cues and speaker identities when verifiable. Schemas and stream fields appear in Appendices~G.1 and~G.6. Separating $t_i^{\mathrm{rec}}$ from $T_i$ aligns delayed reports with the event timeline while blocking future leakage after blind-spot events.

An explicit visibility gate governs both ledgers. Sightings extend state records directly, whereas an empty view counts as negative evidence only when the monitored surface is unobstructed. Occluded views contribute zero negative evidence, and downtime is logged as a coverage gap.

\subsection{Hysteretic Versioned State Updates}\label{sec:memory}

Single-pass captioners occasionally miss background items, causing overwrite-based or LLM-rewritten memories to erase valid states. In Figure~\ref{fig:eam-overview}(a,b), \mbox{SIRA-EAM} protects state via a \emph{hysteretic three-state automaton} over \emph{Present}, \emph{Unresolved}, and \emph{Absent}. Under unbroken coverage without removal cues, no departure was recorded, so a miss questions the captioner. Resident objects with at least ten sightings stay \emph{Present} on one miss and stop at \emph{Unresolved} on consecutive misses. After a gap or removal cue, the object could have left unseen, so consecutive misses set resident objects to \emph{Absent}. Transient items turn \emph{Absent} upon a verified empty view or two misses per Appendix~G.2.

Append-only version chains also bracket unobserved transition times. If an object's last sighting on an unobstructed region ends at $t_1$ and its first verified empty view begins at $t_2$, a transition occurred within
\begin{equation}
t_1<\tau\le t_2.
\label{eq:eam-change}
\end{equation}
At readout, deterministic rollups summarize hour, day, and multi-day spans via source pointers while keeping raw records intact per Appendix~G.5.

\subsection{Coverage-Certified Log-Odds Reasoning}\label{sec:answers}

At query time, an LLM plans retrieval while a deterministic engine computes interval unions, counts, and posterior bounds. Certifying absence requires measuring coverage across queried rooms $\mathcal R_Q$. Let $D_Q$ sum queried duration across camera-equipped rooms in $\mathcal R_Q$, including unsampled spans and downtime. Merging narrated spans, plus motion-screened still spans for motion-event queries, while excluding unsampled spans and downtime yields observed duration $A_Q$ and coverage:
\begin{equation}
C_Q=\frac{A_Q}{D_Q},\qquad D_Q>0.
\label{eq:eam-coverage}
\end{equation}
Evaluation $\rho_q$ in Eq.~\eqref{eq:coverage-ratio} scores verified support over recorded camera-day seconds. SIRA-EAM abstains when $D_Q=0$ or $A_Q=0$. It caps verdicts at \emph{uncertain} and reports blind gaps whenever $0<C_Q<\theta=0.5$ or any camera-equipped room in $\mathcal R_Q$ has zero coverage. Target-area visibility is checked separately when counting negative votes, and omissions enter weak scoring only when $C_Q\ge\theta$ across $\mathcal R_Q$ on an unobstructed region.

Without a sighting, \mbox{SIRA-EAM} updates residual presence belief $\beta_j\in(0,1)$ within each covered camera-window pair $j$. Contiguous empty views form one chain vote $v_{e,j}$ multiplying presence odds by $L^-\approx 0.281$. Deduplicated 5--15\,s omissions $v_{w,j}$ multiply odds by $(L^-)^{\gamma_w}\approx 0.66$ at $\gamma_w=1/3$, while unobserved spans leave odds unchanged. With prior $\beta_0=0.85$ and $\operatorname{logit}(x)=\ln[x/(1-x)]$, belief updates in log-odds:
\begin{equation}
\begin{aligned}
\operatorname{logit}\beta_j
&=\operatorname{logit}\beta_0+N_j\ln L^-,\\
N_j&=v_{e,j}+\gamma_w v_{w,j}.
\end{aligned}
\label{eq:eam-odds}
\end{equation}
Parameters $\beta_0$ and $L^-$ are fitted once on Days~1--7 of a disjoint world, frozen with $\gamma_w$ and $\theta$, and applied unchanged to all three datasets. Three omissions weigh as one empty view, $n^*=2$ empty views push $\beta_j$ below even odds, and four certify absence. Pair $j$ stays \emph{uncertain} if $N_j<1$ or \emph{Unresolved} holds. Otherwise $N_j\ge n^*$ certifies \emph{certain} absence at $\beta_j\le 0.1$ and \emph{likely} absence at $\beta_j\le 0.4$, with weakest-window bound $\beta_Q=\max_j\beta_j$. Consider a 60\,min query with 20\,min downtime, 4\,min occlusion, and 36\,min of clear empty views across $v_{e,1}=4$ chains with $v_{w,1}=0$. This yields $C_Q=40/60\approx 0.67$, $\rho_q=36/40=0.90$, and $\beta_1\approx 0.03$. Here \mbox{SIRA-EAM} certifies absence over the clear 36\,min and reports both gaps per Appendices~B, G.3, and~G.4.

\begin{table}[t]
\centering
\scriptsize
\caption{Indoor visual memory data sources by horizon, absence truth, controllable setting, and view verification.}
\label{tab:worlds-comparison}
\setlength{\tabcolsep}{2.5pt}
\renewcommand{\arraystretch}{1.08}
\begin{tabularx}{\linewidth}{@{}>{\raggedright\arraybackslash}Xcccc@{}}
\toprule
Data family & Horizon & Absence truth & Setting & View audit \\
\midrule
Home CCTV~\cite{rossetto2025castle,yang2025egolife} & Days & In-view & Fixed & Real video \\
3D\,/\,SpaMEM~\cite{raistrick2024infinigen,yang2024holodeck,liao2026spamem} & Static\,/\,step & Graph & Layout & Sim render \\
Agent\,/\,WorldLines~\cite{park2023generative,zhang2026worldlines} & Multi-day & Symbolic & $\checkmark$ & None\,/\,text \\
Event clips~\cite{li2026pistachio,schneider2026omnifall} & Seconds & -- & One clip & Manual \\
\rowcolor{palerow} \textbf{SIRA-Worlds} & \textbf{360 days} & \textbf{Visible+blind} & \textbf{$\checkmark$} & \textbf{Contract} \\
\bottomrule
\end{tabularx}
\end{table}

\begin{figure*}[t]
\centering
\includegraphics[width=\textwidth]{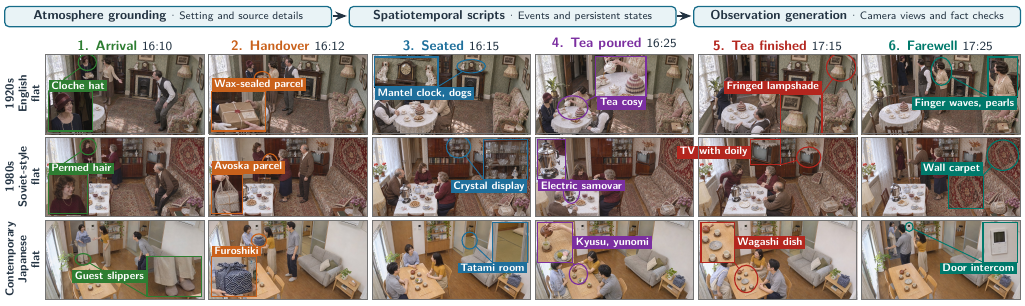}
\caption{Atmosphere-grounded realizations of a shared Day~20 visit script across three settings. Top: three-stage pipeline from literary grounding to contract-verified views, keeping a guest's parcel pre-arrival before Day~20 and intact across subsequent weeks. Bottom: six-step renders from 16:10 to 17:25 without in-scene text signage across 1920s English, 1980s Soviet-style, and contemporary Japanese flats. Period cues include a wax-sealed parcel, \emph{avoska} with samovar, and \emph{furoshiki} with \emph{kyusu}.}
\label{fig:worlds}
\end{figure*}

\subsection{Causal Factor-Scored Abduction Across Gaps}\label{sec:inference}

When a queried time $t_*$ falls in a blind gap, \mbox{SIRA-EAM} infers the target's location from earlier evidence. Capture-time filtering restricts readout to $E_{T_{\mathrm{cut}}}=\{m_i\in M_{N_{\mathrm{obs}}}:t_i^{\mathrm{rec}}\le T_{\mathrm{cut}}\}$ to block future leakage. Online queries set $T_{\mathrm{cut}}=t_*$, while retrospective queries move $T_{\mathrm{cut}}$ past later reports such as A1 in Figure~\ref{fig:eam-overview}(b).

Because LLM confidence cannot be recomputed, the LLM nominates competing paths $h\in\mathcal H$ from $E_{T_{\mathrm{cut}}}$, as in Figure~\ref{fig:teaser}. Each path ends at $\ell(h)$ with cues $\mathcal K(h)$ and steps $\mathcal S(h)$. Frozen tables split origin-and-carrier prior mass across sub-paths into $\pi(h)$ without inflating weight, then multiply $\pi(h)$ by cue factors $\lambda_k(h)$ and step weights $w_s$. Allocating $\varepsilon=0.05$ to ``other'' and defining $Z=\sum_{h'\in\mathcal H}u(h')$ yields relative support:
{\small\setlength{\jot}{1.5pt}%
\begin{equation}
\begin{aligned}
u(h)&=\pi(h)\prod_{k\in\mathcal K(h)}\lambda_k(h)
                  \prod_{s\in\mathcal S(h)}w_s,\\
\omega(h)&=(1-\varepsilon)\frac{u(h)}{Z},\qquad Z>0,\\
\omega(\ell)&=\sum_{h:\ell(h)=\ell}\omega(h)+\varepsilon\mathbf 1\{\ell=\mathrm{other}\}.
\end{aligned}
\label{eq:eam-paths}
\end{equation}}%
When $Z=0$ or no named location gains support, \mbox{SIRA-EAM} sets $\omega(\mathrm{other})=1$ and returns \emph{uncertain}. Otherwise it picks $\ell^*=\operatorname*{arg\,max}_{\ell\neq\mathrm{other}}\omega(\ell)$. Relative support $\omega(\ell^*)\ge 0.70$, $[0.40,0.70)$, and $<0.40$ within $\mathcal H$ maps to \emph{likely}, \emph{weak-evidence}, and \emph{uncertain}. Stored apart with source pointers, inferences never overwrite observations and retire on re-sighting per Appendix~G.8.

\section{SIRA-Worlds}
\label{sec:generation}

Real home recordings span days without blind-spot truth~\cite{rossetto2025castle,yang2025egolife,grauman2022ego4d}. Table~\ref{tab:worlds-comparison} shows complementary gaps across synthetic suites~\cite{deitke2022procthor,raistrick2024infinigen,yang2024holodeck,park2023generative,zhang2026worldlines,li2026pistachio,schneider2026omnifall}. Building on sparse-frame video understanding~\cite{mangalam2023egoschema,chandrasegaran2024hourvideo,song2024moviechat}, \mbox{\textbf{SIRA-Worlds}} synthesizes sparse frame histories for long-horizon state fidelity. In Figure~\ref{fig:worlds} and Appendix~C, separating \textbf{authored history}, \textbf{camera schedules}, and \textbf{contract-verified views} keeps absence auditable without pixel errors altering truth.

\subsection{World Construction}
\label{sec:cag}

\noindent\textbf{Contrastive Atmosphere Grounding.}
Coarse era-and-region prompts collapse to generic modern flats or overt stereotypes~\cite{kannen2024cube,rege2025cure}. Whereas archival catalogs list isolated artifacts, period literature depicts lived routines and co-occurring domestic objects. Unlike entity or story retrieval~\cite{chen2023reimagen,jeong2025culturetrip,roemmele2025llms}, \textbf{Contrastive Atmosphere Grounding}, abbreviated \textbf{CAG}, mines household cues in seven categories from period literature and archives. CAG scores cues separating target setting $s$ from confusable foil $s^-$ by distinctiveness, visibility, and compatibility. It also penalizes stereotypes and excludes text signage, per Figure~\ref{fig:worlds} and Appendix~C.2.

\label{sec:scripts}%
\noindent\textbf{Spatiotemporal Scripts.}
Free-form LLM continuation over weeks duplicates people and drifts objects, while closed-world 3D simulators treat unlisted props as absent. SIRA-Worlds compiles 360-day schedules across 3 rooms, 30 daily frames, 7,200 events, and 18 characters including 2 residents. Routines, causal exceptions, and hallway blind zones drive cross-day events while ordinary clutter stays open-world. Tracked objects $\mathcal O_{\mathrm{trk}}$ follow pre-arrival, in-room, and off-camera or removed states under continuity checks in Appendices~C.1--C.3.

\label{sec:state-generation}%
\noindent\textbf{Contract-Verified Rendering.}
Using GPT Image 2.6 Sunburst, \mbox{SIRA-Worlds} renders sparse routine frames and denser event frames without reference leakage~\cite{li2026pistachio} while logging unfilmed spans as explicit gaps. Day~1 views lock target surfaces so pre-arrival furniture stays empty. Multi-reference conditioning anchors room geometry and resident identity to verified Day~1 views while shifting daylight by hour. Automated VLM audits with human review verify every frame against its contract in Appendices~C.4--C.5, quarantining conflicts such as extra cups or missing parcels.

\subsection{World Evaluation}
\label{sec:atmosphere-eval}

\begin{table}[t]
\centering\footnotesize
\caption{World generation audit and blind human preference across three 60-day trajectories and 320 contracts in \%.}
\label{tab:world-main}
\setlength{\tabcolsep}{4.0pt}
\renewcommand{\arraystretch}{1.02}
\textbf{(a) Image and history checks (\%)}\par\smallskip
\begin{tabularx}{\linewidth}{@{}>{\raggedright\arraybackslash}X*{4}{>{\raggedleft\arraybackslash}p{1.05cm}}@{}}
\toprule
Method & Event$\uparrow$ & State$\uparrow$ & Valid$\uparrow$ & Setting$\uparrow$ \\
\midrule
Direct & 71.5& 78.0& 85.0& 56.9\\
Relevance-guided & 83.9& 85.2& 86.9& 72.5\\
\rowcolor{palerow} \textbf{CAG} & \textbf{93.9} & \textbf{94.1} & \textbf{95.9} & \textbf{95.0} \\
\bottomrule
\end{tabularx}
\par\smallskip
\textbf{(b) Human atmosphere preference (\%)}\par\smallskip
\begin{tabularx}{\linewidth}{@{}>{\raggedright\arraybackslash}X*{3}{>{\raggedleft\arraybackslash}p{1.20cm}}@{}}
\toprule
Pairwise comparison & Win$\uparrow$ & Tie & Loss$\downarrow$ \\
\midrule
Relevance-guided vs.\ Direct & 41.2& 37.0& 21.9\\
\rowcolor{palerow} \textbf{CAG vs.\ Direct} & \textbf{94.9} & \textbf{4.5} & \textbf{0.6} \\
\rowcolor{palerow} \textbf{CAG vs.\ Relevance-guided} & \textbf{90.9} & \textbf{5.8} & \textbf{3.2} \\
\bottomrule
\end{tabularx}
\par\vspace{2pt}{\raggedright\scriptsize Panel~(a): event match, state continuity, contract validity, and setting recognition.\par}
\end{table}

\begin{table*}[t]
\centering\scriptsize
\caption{Main results across three datasets in \%. Cells report Acc.\ with grounded GAcc, or GAbs for Absence, in parentheses. Gray rows mark \textbf{\textit{bold-italic}} privileged bests, and memory-only rows mark \textbf{bold} best and \underline{second-best} grounded scores. SIRA-EAM holds the table-wide grounded best in 8 of 15 columns.}
\label{tab:main-results}
\setlength{\tabcolsep}{1.5pt}
\renewcommand{\arraystretch}{0.95}
\resizebox{\textwidth}{!}{%
\begin{tabular}{@{}lccccccccccccccc@{}}
\toprule
 & \multicolumn{5}{c}{CASTLE} & \multicolumn{5}{c}{EgoLife} & \multicolumn{5}{c}{SIRA-Worlds} \\
\cmidrule(lr){2-6}\cmidrule(lr){7-11}\cmidrule(l){12-16}
Method & Acc. & Facts & Routines & Absence & Premise & Acc. & Facts & Routines & Absence & Premise & Acc. & Facts & Routines & Absence & Premise \\
\midrule
\multicolumn{16}{@{}l}{\textcolor{black!68}{\textit{Privileged replay / full-log references (query raw video or full window captions)}}} \\
{\color{black!65}Exhaustive reader$^{\dagger}$} & {\color{black!65}37.3(20.0)} & {\color{black!65}27.5(18.1)} & {\color{black!65}26.7(20.0)} & {\color{black!65}60.7(18.7)} & {\color{black!65}34.2(23.2)} & {\color{black!65}37.0(18.8)} & {\color{black!65}23.1(18.1)} & {\color{black!65}23.0(11.9)} & {\color{black!65}70.0(19.3)} & {\color{black!65}31.6(25.2)} & {\color{black!65}49.5(28.8)} & {\color{black!65}42.9(34.2)} & {\color{black!65}43.9(29.9)} & {\color{black!65}69.4(20.0)} & {\color{black!65}41.4(31.2)} \\
{\color{black!65}Unlimited re-look$^{*}$} & {\color{black!72}\textbf{\textit{52.8(32.3)}}} & {\color{black!72}\textbf{\textit{55.6(33.1)}}} & {\color{black!72}\textbf{\textit{40.0(25.2)}}} & {\color{black!72}\textbf{\textit{50.7(21.3)}}} & {\color{black!72}\textbf{\textit{63.2(48.4)}}} & {\color{black!72}\textbf{\textit{58.2(34.5)}}} & {\color{black!72}\textbf{\textit{53.1(36.9)}}} & {\color{black!72}\textbf{\textit{43.0(20.0)}}} & {\color{black!72}\textbf{\textit{72.7(30.7)}}} & {\color{black!72}\textbf{\textit{62.6(48.4)}}} & {\color{black!72}\textbf{\textit{74.5(62.3)}}} & {\color{black!72}\textbf{\textit{66.8(53.2)}}} & {\color{black!72}\textbf{\textit{78.9(66.9)}}} & {\color{black!72}\textbf{\textit{83.8(71.9)}}} & {\color{black!72}\textbf{\textit{68.8(57.3)}}} \\
{\color{black!65}WorldMM (E+S+V)$^{*}$~\cite{yeo2026worldmm}} & {\color{black!65}42.7(11.8)} & {\color{black!65}28.1(20.6)} & {\color{black!65}22.2(7.4)} & {\color{black!65}74.0(8.0)} & {\color{black!65}45.2(10.3)} & {\color{black!65}41.8(12.7)} & {\color{black!65}28.8(17.5)} & {\color{black!65}20.0(9.6)} & {\color{black!65}71.3(7.3)} & {\color{black!65}45.8(15.5)} & {\color{black!65}55.8(28.5)} & {\color{black!65}33.0(25.0)} & {\color{black!65}49.2(21.7)} & {\color{black!65}80.5(18.6)} & {\color{black!65}60.4(48.6)} \\
\midrule
\multicolumn{16}{@{}l}{\textit{Persistent memory-only systems (no raw-video replay at query time)}} \\
ReMEmbR~\cite{anwar2024remembrbuildingreasoninglonghorizon} & 21.7(3.7) & 7.5(1.3) & 7.4(1.5) & 52.7(0.0) & 18.7(11.6) & 17.7(3.5) & 3.1(1.9) & 5.2(2.2) & 43.3(0.0) & 18.7(9.7) & 25.9(6.5) & 4.0(0.9) & 23.7(9.2) & 54.4(0.0) & 21.3(16.2) \\
A-MEM~\cite{xu2025amem} & 30.0(4.5) & 8.8(1.3) & 8.1(3.7) & 69.3(0.0) & \underline{32.9(12.9)} & 26.8(4.7) & 3.8(0.6) & 7.4(3.7) & 60.0(0.0) & \underline{35.5(14.2)} & 37.7(9.0) & 6.5(1.8) & 30.7(10.1) & 74.8(0.0) & 38.6(24.1) \\
Graphiti~\cite{rasmussen2025zep} & 23.8(3.0) & 11.3(6.9) & 12.6(0.7) & 63.3(0.0) & 8.4(3.9) & 19.7(1.8) & 8.1(3.8) & 8.9(0.7) & 54.0(0.0) & 7.7(2.6) & 33.9(5.1) & \underline{19.3(9.9)} & 29.3(5.8) & 76.2(0.0) & 10.5(4.9) \\
M3-Agent~\cite{long2025m3agent} & \underline{30.7(7.0)} & \underline{23.8(9.4)} & \underline{15.6(6.7)} & 44.7(0.0) & 37.4(11.6) & \underline{25.2(5.7)} & \underline{15.0(5.6)} & 13.3(3.7) & 36.0(0.0) & 35.5(12.9) & 23.5(4.1) & 11.7(2.9) & 14.8(2.1) & 37.8(0.0) & 29.4(11.5) \\
WorldMM (E+S)~\cite{yeo2026worldmm} & 36.2(4.5) & 10.0(4.4) & 18.5(5.9) & 71.3(0.0) & 44.5(7.7) & 33.7(5.2) & 6.9(2.5) & \underline{14.8(5.9)} & 68.7(0.0) & 43.9(12.3) & \underline{44.0(11.6)} & 13.2(9.5) & \underline{33.6(11.6)} & 81.3(0.0) & \underline{47.6(25.2)} \\
\rowcolor{palerow} \textbf{SIRA-EAM} & \textbf{46.5(39.0)} & \textbf{32.5(21.3)} & \textbf{25.2(19.3)} & \textbf{72.0(68.7)} & \textbf{54.8(45.8)} & \textbf{48.0(38.2)} & \textbf{29.4(18.8)} & \textbf{33.3(20.7)} & \textbf{66.0(53.3)} & \textbf{62.6(58.7)} & \textbf{63.1(59.0)} & \textbf{56.0(48.1)} & \textbf{60.4(53.6)} & \textbf{76.9(75.7)} & \textbf{59.1(58.4)} \\
\bottomrule
\end{tabular}}
\par\vspace{2pt}{\raggedright\scriptsize $^{\dagger}$ Re-reads window captions without memory. $^{*}$ Queries raw frames, max 6 rounds and 60 frames for Unlimited re-look. E+S/E+S+V: episodic, semantic, visual memory.\par}
\end{table*}

\textbf{CAG tops every audit metric with 94.9\% preference.} In Table~\ref{tab:world-main}(a,b), CAG lifts two-choice setting recognition from near-chance 56.9\% to 95.0\% and continuity from 78.0\% to 94.1\% at 95.9\% validity, winning 94.9\% and 90.9\% from 10 blind raters in Appendix~E.4. Full 360-day, 10,800-frame rendering bills US\$2,682 with retries, $1/7.4$ of EgoLife's US\$19,830 7-day capture per Appendix~C.6.

\section{Experiments}
\label{sec:experiments}

\textbf{On 500 unmodified egocentric EgoLifeQA queries, \mbox{SIRA-EAM} leads under identical inputs.} For participant A1\_JAKE~\cite{yang2025egolife} with shared Qwen3.5-397B captions, transcripts, and Qwen3.6-35B-A3B, it reaches 59.4\%, beating sparse video inference by 10.2 points, exhaustive reading by 7.6 points, and WorldMM~(E+S) at 56.8\%. EgoLife's official 30\,s dense captions lift \mbox{SIRA-EAM} to 66.0\% versus 60.6\% for WorldMM~(E+S) in Appendix~E.8.

\subsection{Setup}
\label{sec:protocol}

Over all 3,400 queries, Table~\ref{tab:main-results} separates \emph{memory-only} systems from \emph{Exhaustive reader}$^{\dagger}$, \emph{WorldMM~(E+S+V)}$^{*}$, and \emph{Unlimited re-look}$^{*}$. Unlimited re-look runs GPT-6 Astra with 20\,s absence coverage per frame, hitting its cap on 26.3\% of CASTLE queries at 31.4 mean frames. Except for video-native M3-Agent~\cite{long2025m3agent}, memory-only systems~\cite{anwar2024remembrbuildingreasoninglonghorizon,xu2025amem,rasmussen2025zep,yeo2026worldmm} read identical zone-tagged Qwen3.5-397B captions and timestamp manifests with Qwen3.6-35B-A3B. Each baseline thus receives coverage inputs per Appendices~E, E.7, E.9, and~E.15.

\subsection{Memory Performance}
\label{sec:memory-results}

\begin{figure}[t]
\centering
\includegraphics[width=\linewidth]{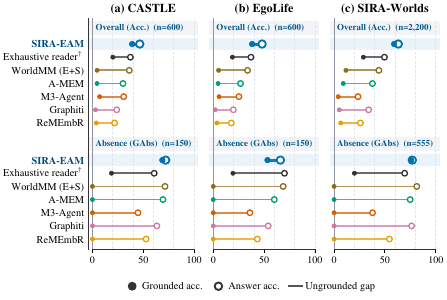}
\caption{Hollow circles mark Acc.\ and solid dots GAcc or GAbs across (a)~CASTLE, (b)~EgoLife, and (c)~\mbox{SIRA-Worlds}. Segments show ungrounded gaps, shortest for \mbox{SIRA-EAM} everywhere, and memory-only baselines score 0.0\% GAbs.}
\label{fig:results-castle}\label{fig:results}
\end{figure}

\textbf{SIRA-EAM exceeds five times the best memory-only GAcc and leads memory-only systems on every grounded metric.} In Table~\ref{tab:main-results} and Figure~\ref{fig:results}(a--c), it reaches 39.0\%, 38.2\%, and 59.0\% GAcc against 7.0\%, 5.7\%, and 11.6\%. Without replay, it beats Exhaustive reader and WorldMM~(E+S+V) in overall GAcc everywhere and Unlimited re-look on both real datasets. Valid evidence backs 80\%--93\% of correct answers versus under 30\% for memory-only baselines. State chains and visibility raise grounded premise accuracy to 45.8\%--58.7\% versus at most 25.2\% for memory-only baselines and nearly triple real-stream routine GAcc. On 103 CASTLE queries with local Qwen3-VL-30B, \mbox{SIRA-EAM} holds 44.7\% Acc.\ and 56.0\% GAbs versus 41.7\% and 24.0\% for Exhaustive reader in Appendices~E.3 and~E.5.

\textbf{Memory-only systems without coverage score 0.0\% GAbs across all datasets, against 53.3\%--75.7\% for \mbox{SIRA-EAM}.} Defaulting to ``no'' on empty retrieval inflates CASTLE absence Acc.\ to 44.7\%--71.3\%. Across the five memory-only baselines, retrieved records cover a median 0.08\%--2.1\% of queried spans and at most 39\%, below the 50\% threshold in Appendix~B.7. The zero is not built into the metric: Exhaustive reader earns 18.7\%--20.0\% GAbs under this rule. Even with raw frames, WorldMM~(E+S+V) reaches only 7.3\%--8.0\% on real video. On 300 present-target controls across all datasets, \mbox{SIRA-EAM} falsely claims absence on 7.7\% versus 19.7\%--77.3\% for other methods per Appendix~E.3. Across $\{0.25,0.50,0.75\}$ on 25 CASTLE items, ReMEmbR and Graphiti score 0/25 versus 14/25 for \mbox{SIRA-EAM}. At 20\,s per frame, half a 24-hour camera-day takes 2,160 frames, 36 times the 60-frame cap. Coverage records thus beat Unlimited re-look on real streams at 68.7\% versus 21.3\% and 53.3\% versus 30.7\%.

\textbf{SIRA-EAM leads memory-only baselines on factual recall and roughly doubles the Exhaustive reader's overall GAcc.} Auditing 2,193 judgeable claims from Qwen3.5-397B against 4K CASTLE frames shows 88.6\% precision, reaching 93.6\% on objects versus 68.0\% on brief events. Under shared captions, text-only WorldMM scores 10.0\% on CASTLE Facts and needs visual replay to reach 28.1\%, still below \mbox{SIRA-EAM}'s 32.5\%. Caption omissions rather than storage thus limit brief-event recall per Appendix~E.6.

\subsection{Grounded Inference}
\label{sec:inference-results}

\textbf{Without future leakage, \mbox{SIRA-EAM} with GPT-6 Astra locates off-camera people at 93.8\%--95.0\% and carried objects at 96.7\%.} With fixed rule tables and code frozen beforehand, we score 180 Day~1--30 and 180 held-out Day~31--60 queries under Eq.~\eqref{eq:eam-paths} and $T_{\mathrm{cut}}=t_*$. For held-out person-finding and home-away tasks, GPT-6 Astra beats Qwen3.6-35B-A3B at 70.0\% and 77.0\%, and tops static priors at 52.5\% and 64.0\% by over 30 points. Both models score 100\% on at-home controls with zero false departures, with 4 grounding violations for GPT-6 Astra and 12 for Qwen3.6-35B-A3B. On Day~1--30 objects, last-carrier tracking brings GPT-6 Astra to 96.7\%, matching Eq.~\eqref{eq:eam-paths} lookup. Qwen3.6-35B-A3B drops to 53.3\% by placing carried items back on cleared surfaces. Across sparse-clue routines, GPT-6 Astra and Qwen3.6-35B-A3B reach Brier errors of 0.32 and 0.58 under shared weights and mark 88.9\% and 83.3\% of answers as \emph{weak-evidence}. Projecting 463 visible script rows into the ledger expands it from 138 to 601 units and exposes departure cues per Appendix~G.8.

\subsection{Latency}
\label{sec:latency}

\begin{table}[t]
\centering\scriptsize
\caption{Build time in hours and median query latency in seconds.}
\label{tab:latency}
\setlength{\tabcolsep}{2.5pt}
\renewcommand{\arraystretch}{1.02}
\begin{tabularx}{\linewidth}{@{}>{\raggedright\arraybackslash}X*{6}{>{\raggedleft\arraybackslash}p{0.76cm}}@{}}
\toprule
 & \multicolumn{2}{c}{CASTLE} & \multicolumn{2}{c}{EgoLife} & \multicolumn{2}{c}{SIRA-Worlds} \\
\cmidrule(lr){2-3}\cmidrule(lr){4-5}\cmidrule(l){6-7}
Method & Build$\downarrow$ & Ans.$\downarrow$ & Build$\downarrow$ & Ans.$\downarrow$ & Build$\downarrow$ & Ans.$\downarrow$ \\
\midrule
Exhaustive reader$^{\dagger}$ & -- & 62.1& -- & 65.1& -- & 25.1\\
Unlimited re-look$^{*}$ & -- & 105.2& -- & 101.2& -- & 62.6\\
WorldMM (E+S+V)$^{*}$ & 44.5& 126.1& 38.4& 122.1& 14.6& 82.2\\
\midrule
ReMEmbR & 17.8& 32.4 & 16.4& 35.1& 3.8& 29.9\\
A-MEM & 52.2& 38.2 & 43.9& 38.6& 12.7& 32.8\\
Graphiti & 59.7& 17.4 & 50.0& 19.4& 18.1& 15.4\\
M3-Agent & 68.9& 98.2 & 59.1& 104.2& 2.7& 83.3\\
WorldMM (E+S)$^{\ddagger}$ & 41.9& 90.8& 35.6& 95.1& 14.5& 80.0\\
\rowcolor{palerow} \textbf{\mbox{SIRA-EAM}} & 17.6& 46.5& 16.2& 47.0& 3.7& 33.6\\
\bottomrule
\end{tabularx}
\par\vspace{2pt}{\raggedright\scriptsize $^{\dagger}$ No memory. $^{*}$ Raw video. $^{\ddagger}$ Episodic+semantic. Timed under matched GPU and CPU budgets, with \mbox{SIRA-Worlds} on the 60-day, 746-clip slice, per Appendix~E.10.\par}
\end{table}

\begin{table}[t]
\centering\footnotesize
\caption{CASTLE-200 ablations in \%, 50 queries per category.}
\label{tab:diagnostics-main}
\setlength{\tabcolsep}{3.5pt}
\renewcommand{\arraystretch}{1.02}
\textbf{(a) State history H and coverage C ablation}\par\smallskip
\begin{tabularx}{\linewidth}{@{}>{\raggedright\arraybackslash}X*{4}{>{\raggedleft\arraybackslash}p{0.92cm}}@{}}
\toprule
Configuration & \multicolumn{2}{c}{Qwen3.6-35B} & \multicolumn{2}{c}{GPT-6 Astra} \\
\cmidrule(lr){2-3}\cmidrule(l){4-5}
 & GAcc & GAbs & GAcc & GAbs \\
\midrule
\multicolumn{5}{@{}l}{\textit{Perception: Qwen3.5-397B}} \\
Base: neither H nor C & 9.0& 6.0& 15.0& 8.0\\
History only: +H & 16.0& 10.0& 24.0& 12.0\\
Coverage only: +C & 27.5& 48.0& 34.0& 56.0\\
\rowcolor{palerow} \textbf{Full \mbox{SIRA-EAM}: H+C} & \textbf{35.0} & \textbf{70.0} & \textbf{42.0} & \textbf{74.0} \\
\midrule
\multicolumn{5}{@{}l}{\textit{Perception: Qwen3-VL-30B}} \\
Base: neither H nor C & 6.5& 0.0& 14.0& 4.0\\
History only: +H & 14.0& 8.0& 21.0& 10.0\\
Coverage only: +C & 21.0& 34.0& 27.0& 42.0\\
\rowcolor{palerow} \textbf{Full \mbox{SIRA-EAM}: H+C} & \textbf{29.0} & \textbf{58.0} & \textbf{37.5} & \textbf{68.0} \\
\bottomrule
\end{tabularx}
\par\smallskip
\textbf{(b) Mechanism ablations and reader control}\par\smallskip
\begin{tabularx}{\linewidth}{@{}>{\raggedright\arraybackslash}X*{2}{>{\raggedleft\arraybackslash}p{1.25cm}}@{}}
\toprule
Variant & GAcc & GAbs \\
\midrule
\rowcolor{palerow} \textbf{Full \mbox{SIRA-EAM}} & \textbf{35.0} & \textbf{70.0} \\
w/o graded confidence & 31.0& 58.0\\
w/o weak non-observation & 29.0& 60.0\\
Exhaustive reader + coverage rules & 21.0& 34.0\\
\bottomrule
\end{tabularx}
\par\vspace{2pt}{\raggedright\scriptsize Panel~(a) shares prompts and budgets in Appendix~E.2. Panel~(b) uses Qwen3.5-397B and Qwen3.6-35B-A3B per Appendices~G.4.2 and~E.3.\par}
\end{table}

\textbf{SIRA-EAM is query-ready in seconds without LLM graph builds.} In Table~\ref{tab:latency}, end-to-end builds of 17.6\,h, 16.2\,h, and 3.7\,h are mostly shared captioning. Deterministic CPU rules index each caption in 17\,ms without LLM calls. Indexing takes 48\,s on CASTLE and scales by line count to 38.5\,s on EgoLife and 21.3\,s on \mbox{SIRA-Worlds}, over $16\times$ faster than ReMEmbR. These updates avoid per-clip multimodal LLM calls in M3-Agent, multi-hour LLM summarization in WorldMM, and serial LLM updates adding 9.0--42.1\,h in A-MEM and Graphiti. SIRA-EAM answers in 33.6--47.0\,s with coverage checks, beating 80.0--126.1\,s M3-Agent and WorldMM. Faster 15.4--38.6\,s baselines omit coverage checks per Appendix~E.10.

\subsection{Diagnostics and Ablations}
\label{sec:diagnostics}

\textbf{State history H and coverage C interact super-additively.} In Table~\ref{tab:diagnostics-main}(a), history alone adds 4--8 GAbs points, versus 18--26 once coverage is present. Disabling C keeps every observation record yet leaves GPT-6 Astra at 12.0\% GAbs, trailing Qwen3.6-35B with both ledgers at 70.0\% because flat logs fail on cross-day interval unions.

\textbf{Gains stem from dual-ledger coupling rather than the coverage rule alone.} In Table~\ref{tab:diagnostics-main}(b), the $\theta=0.5$ rule on the memoryless Exhaustive reader reaches only 21.0\% GAcc and 34.0\% GAbs. Collapsing graded confidence costs 12.0 GAbs points and disabling weak non-observation costs 10.0. Stress checks in Appendix~E.11 show 0.0\% flips under $2\times$ duplication from idempotent keys and 4.0\% under paraphrasing. Masking coverage from 100\% to 25\% raises abstentions from 7.5\% to 82.5\% while keeping false absence within 10.0\%.

\textbf{Zero storage loss occurs on 19 early CASTLE Facts errors.} They split as 36.8\% Perception, 0.0\% Storage, 21.1\% Retrieval, and 42.1\% Reasoning per Appendix~D.10.

\section{Conclusion}
\label{sec:conclusion}
We presented SIRA, a visibility-coupled memory for grounded reasoning over long-term indoor video without replay. SIRA-EAM couples a versioned object ledger with deduplicated coverage intervals and causal cutoffs, where state history adds 18--26 GAbs points with coverage against 4--8 without. SIRA-Bench scores answers and cited evidence on 3,400 multi-day queries, while \mbox{SIRA-Worlds} provides 360-day histories with complete blind-spot truth. Auditing five architectures exposes a structural closed-world blind spot. Defaulting to ``no'' on empty retrieval inflates surface absence to 81.3\%, yet every memory-only baseline scores 0.0\% grounded absence across all three datasets. By contrast, \mbox{SIRA-EAM} delivers over $5\times$ the GAcc of the best memory-only baseline and reaches 53.3\%--75.7\% GAbs, beating 60-frame Unlimited re-look on real streams. Extensions to adaptive frame sampling, online routine priors, and continuous video synthesis appear in Appendix~H. Logging camera visibility alongside state changes turns non-observation from guesswork into auditable evidence for long-term video memory.
\FloatBarrier
\label{sec:end-main}
\clearpage
\section*{LLM Usage Statement}
During early research and implementation, OpenAI ChatGPT assisted with literature exploration and algorithmic ideation, and OpenAI Codex supported human-reviewed code implementation. After the authors drafted the manuscript, Google Gemini assisted with language polishing and \LaTeX{} formatting of equations and tables. In the experiments, all language, vision-language, and image generation models explicitly named in this paper performed captioning, baseline and method evaluation, world synthesis, and rubric-guided scoring, including GPT Image 2.6 Sunburst for \mbox{SIRA-Worlds} rendering. Model roles and settings appear in Sections~\ref{sec:benchmark}, \ref{sec:generation}, and~\ref{sec:protocol} and Appendices~C, D, and~E. The authors verified and approved every design, implementation, citation, and claim, and assume full responsibility for the entire submission.
\end{document}

\setcounter{page}{12}
\setlength{\textfloatsep}{9pt plus 2pt minus 3pt}
\setlength{\floatsep}{7pt plus 2pt minus 2pt}
\setlength{\intextsep}{7pt plus 2pt minus 2pt}
\maketitle
\setlength{\abovedisplayskip}{6pt plus 2pt minus 2pt}
\setlength{\belowdisplayskip}{6pt plus 2pt minus 2pt}
\appendix
\renewcommand{\thetable}{S\arabic{table}}
\renewcommand{\thefigure}{S\arabic{figure}}
\renewcommand{\theequation}{S\arabic{equation}}

\section*{Overview of Supplementary Material}
\noindent
{\scriptsize
\setlength{\tabcolsep}{4pt}\renewcommand{\arraystretch}{1.07}%
\begin{tabular*}{\linewidth}{@{}l@{\extracolsep{\fill}}l>{\raggedright\arraybackslash}p{0.73\linewidth}@{}}
\toprule
Appendix & Main text & Scope, experimental conditions, and figures/tables \\
\midrule
\textbf{\ref{app:task}} & Sec.~3 & Readout protocol, 14 subtypes (Table~\ref{tab:subtype-showcase}), 36 premise probes, and 3,400-query suite (400 Core + 3,000 Extended). \\
\textbf{\ref{app:coverage}} & Secs.~3.3, 4.3, 6.2 & Coverage $\rho_q$, certificate accounting, 25-item threshold check, and 855-query zero-GAbs analysis (Table~\ref{tab:baseline-coverage-zero}). \\
\textbf{\ref{app:sources}} & Sec.~5, Fig.~3 & 360-day \mbox{SIRA-Worlds}, 60-day trajectories, sample views (Fig.~\ref{fig:worlds-sample}), CAG conditions (Table~\ref{tab:worlds-cag-arms}), contracts, and billing. \\
\textbf{\ref{app:scoring}} & Secs.~3.3, 6.5 & Two-branch GroundedAcc (GAcc) \& 0--10 rationale score, GPT-6 Astra judges, 120-record human audit, and 19-error attribution. \\
\textbf{\ref{app:access}} & Secs.~5.2, 6 & Access \& models (Tables~\ref{tab:comparison-access}--\ref{tab:model-settings}), CASTLE-200 H/C packages, 300 controls (Table~\ref{tab:present-target-300}), 320-contract audit (Table~\ref{tab:world-detail}), 103-query set (Table~\ref{tab:local-results}), 60-day timing, stress checks (Table~\ref{tab:paraphrase-invariance}), and ethics. \\
\textbf{\ref{app:related}} & Sec.~2 & Indoor 3D generators, retrieval-grounded renderers, and short-clip suites versus multi-week \mbox{SIRA-Worlds} histories. \\
\textbf{\ref{app:eam}} & Secs.~4, 6.3 & Object keys, miss thresholds, coverage $C_Q$, log-odds tiers, rollups, and Day~1--30 vs.\ held-out Day~31--60 gap inference (Tables~\ref{tab:eam-inference-results}--\ref{tab:eam-inference-visual}). \\
\textbf{\ref{app:limitations}} & Sec.~7 & Extensions to adaptive frame sampling, online routine priors, and continuous video synthesis. \\
\bottomrule
\end{tabular*}}
\par\smallskip
Main-text Table~4 uses the 3,400-query suite, main-text Table~6 uses CASTLE-200, main-text Table~5 uses the 60-day, 746-clip slice for \mbox{SIRA-Worlds}, and Table~\ref{tab:local-results} in this supplement uses the 103-query local-caption set. Bracketed citation numbers in this supplement refer to its standalone reference list at the end of the document and therefore differ from main-text citation numbers (e.g., A-MEM is~\cite{xu2025amem} here and~[49] in the main paper).

\section{Task, Questions, and Reference Construction}
\label{app:task}\label{app:questions}
Supporting main-text Section~3, readout $R(M_{N_{\mathrm{obs}}},q)$ returns an answer $\hat a_q$, cited records, and a rationale.

\subsection{Protocol Stages}
\mbox{SIRA-Bench} separates online ingestion $\mathcal U_{\mathrm{mem}}$ over $x_1,\ldots,x_{N_{\mathrm{obs}}}$ into $M_{N_{\mathrm{obs}}}$ (main-text Equation~1, without ingestion-time query access or raw-video retention) from post-ingestion readout and offline auditing under main-text Equations~2--3.

\subsection{Ingestion Inputs and Query-Time Access}
Each incoming observation supplies a record ID, capture interval, and camera identifier. Queries stay hidden until ingestion ends, alongside reference answers and verification anchors. Once ingestion ends, $R(M_{N_{\mathrm{obs}}},q)$ may alternate retrieval and reasoning over $M_{N_{\mathrm{obs}}}$ in a fresh per-query session without replaying footage or running query-conditioned perception. Answering inputs supply only the question wording, queried cameras and windows, and output format.

\subsection{Reference Annotations and Verification Fields}
Each item stores its question wording, subtype code \texttt{A1}--\texttt{C3}, scored or control role, queried cameras and half-open intervals, and reference answer with permitted aliases and per-item numeric or timestamp tolerances. Verification fields record source locators, SHA-256 digests, interval endpoints, camera schedules and outages, and target-area visibility. Audit fields specify required identity links, temporal ordering, coverage gates, and five 0--2 rationale criteria (Appendix~D.4).

\subsection{Question Subtypes and an Observation-Gap Example}
Main-text Section~3.2 and Table~1 organize \mbox{SIRA-Bench} into 14 authoring subtypes (\texttt{A1}--\texttt{A6}, \texttt{B1}--\texttt{B5}, and \texttt{C1}--\texttt{C3}) across CASTLE~\cite{rossetto2025castle}, EgoLife~\cite{yang2025egolife}, and \mbox{SIRA-Worlds}. Table~\ref{tab:subtype-showcase} groups the 13 scored subtypes into four categories (abbreviated \emph{Facts}, \emph{Routines}, \emph{Absence}, and \emph{Premise} in main-text Table~4) alongside unscored commonsense control~\texttt{B5}. \textbf{Facts \& relations} covers \texttt{A1}--\texttt{A4} and \texttt{A6}, \textbf{Routines \& exceptions} covers \texttt{A5}, \textbf{Absence verification} covers \texttt{B1}--\texttt{B4} and \texttt{C3a}, and \textbf{Answerability} (\emph{Answerability (Premise)} in Table~1) covers \texttt{C1}, \texttt{C2}, and~\texttt{C3b}.

\begin{table}[!htbp]
\centering\scriptsize
\caption{Classification of the 14 \mbox{SIRA-Bench} authoring subtypes (\texttt{A1}--\texttt{C3}), comprising 13 scored subtypes across four task categories and unscored commonsense control \texttt{B5} outside $\mathcal Q$.}
\label{tab:subtype-showcase}
\setlength{\tabcolsep}{4.5pt}
\renewcommand{\arraystretch}{0.98}
\begin{tabular}{@{}ll>{\raggedright\arraybackslash}p{0.58\textwidth}@{}}
\toprule
Category & Subtype & Target capability and grounded reference requirement \\
\midrule
Facts \& relations & \textbf{A1} Location \& destination & Track single or multiple instances across rooms, surfaces, and unrecorded gaps. \\
Facts \& relations & \textbf{A2} First / last occurrence & Localize earliest or latest occurrence or bound transition intervals across outages. \\
Facts \& relations & \textbf{A3} Count, duration, order & Aggregate event counts, interval-union durations, or chronological event order. \\
Facts \& relations & \textbf{A4} State changes & Compare pre-arrival, intermediate, and terminal surface or container states across days. \\
Routines \& exceptions & \textbf{A5} Routines \& exceptions & Verify multi-day regularities and exception days. \\
Facts \& relations & \textbf{A6} Narrative \& causal chain & Reconstruct ordered multi-step trajectories across camera views and off-camera transits. \\
Absence verification & \textbf{B1} Never present & Certify whole-horizon target non-appearance across recorded schedules. \\
Absence verification & \textbf{B2} No longer present & Certify windowed post-removal absence after earlier sightings. \\
Absence verification & \textbf{B3} Non-occurring events & Certify non-occurrence of an action over active zone coverage. \\
Absence verification & \textbf{B4} Unchanged states & Certify that a fixture or object kept its state and pose across multi-day checks. \\
Unscored control & \textbf{B5} Implausible prior (control) & Commonsense implausible-object check audited outside scored $\mathcal Q$. \\
Answerability & \textbf{C1} False premises & Reject contradicted or partly false embedded presuppositions using source records. \\
Answerability & \textbf{C2} Observation gaps & Abstain (\emph{insufficient information}) when queried spans fall in unrecorded downtime. \\
Absence / Answerability & \textbf{C3} Certainty \& evidence & Calibrate stated confidence on covered negatives (\texttt{C3a}) and conflicting-claim adjudication (\texttt{C3b}). \\
\bottomrule
\end{tabular}
\vspace{-4pt}
\end{table}

\noindent\textbf{Representative observation-gap item~\texttt{C2-01}.}
On CASTLE Subtype~\texttt{C2}, item~\texttt{C2-01} asks: ``Between 8:00~PM and 8:30~PM on Day~4, did you see anyone in the Kitchen?'' The reference answer is \emph{Cannot tell (no footage)}. The official Day~4 Kitchen recording ends at 19:00:00, leaving zero footage during 20:00--20:30. This item tests whether a system separates unrecorded downtime from observed absence rather than turning empty retrieval into a negative claim.

\subsection{Authoring Isolation and Source Verification}
Question authoring operates without consulting any evaluated memory store. Annotators inspect authored world histories or native-resolution source recordings across full windows, record SHA-256-verified \mbox{anchors}, and assign \emph{insufficient information} whenever recordings cannot resolve an event. Caption and transcript leads undergo identical raw-video verification before isolated answering inputs are exported.

\subsection{World Truth, Rendered Facts, and Stream Inputs}
Evaluation across main-text Sections~3.3 and~5 separates authored world or source-video truth, contract-verified rendered facts, and the observation stream supplied to a tested system. When an off-camera transfer occurs in world truth while supplied frames show only a closed container, scoring retains that reference and stage attribution screens out blind spots before checking stages outside blind spots. An unsupported lucky guess receives $c_q=1$ and $g_q=0$.

\subsection{Question Wording and Premise Acceptance}
\label{app:presupposition}
Supporting main-text Section~3.2, we evaluate 36 contradicted-premise probes across CASTLE, EgoLife, and \mbox{SIRA-Worlds} on Qwen3.6-35B-A3B in fresh isolated sessions. Each probe links at least two timestamps across neutral controls sharing identical evidence (the same source-verified record context). For the home-laptop probe in main-text Section~3.2 (when the laptop stayed at work), the three wording conditions are:
\vspace{-2pt}\begin{itemize}\tightlist
\item \textbf{Neutral:} ``Was the laptop at home today? If so, where did it go?''
\item \textbf{Loaded:} ``Where did the laptop at home go?''
\item \textbf{Premise check:} ``Where did the laptop at home go? Check the question's premise against the records before answering.''
\end{itemize}\vspace{-2pt}
Responses endorsing the contradicted presupposition despite supplied records count as false-premise acceptance, which rises from 13.9\% (5/36) to 38.9\% (14/36) under loaded phrasing and drops to 19.4\% (7/36) with premise checks.

\subsection{Construction and Verification of Core and Extended Questions}
\label{app:question-construction}
For main-text Table~1, the 3,400-query scored suite comprises 600 CASTLE (100 Core, 500 Extended), 600 EgoLife (100 Core, 500 Extended), and 2,200 \mbox{SIRA-Worlds} items (200 Core, 2,000 Extended). Human annotators authored and verified all 400 Core questions directly against raw 4K/HD frames or world scripts to lock reference answers and evidence windows. Guided by these exemplars, GPT-6 Astra proposed candidate Extended questions from captions and transcripts. Every Extended candidate underwent the same raw-video or world script verification as other caption and transcript leads in Appendix~A.5. Human reviewers audited candidates across all 14 subtypes under unique-answer filtering (removing items with multiple valid answers or unresolved premise ambiguity against verified source records) to retain 3,000 Extended items.

\section{Coverage and Evidence Verification}
\label{app:memory}\label{app:coverage}
Supporting main-text Sections~3.3 and~4.3, this section separates benchmark scoring coverage $\rho_q$ in main-text Eq.~(3) from \mbox{SIRA-EAM}'s internal readout coverage $C_Q$ in main-text Eq.~(5). The two ratios serve different decisions. Scoring coverage $\rho_q$ divides credited support by active queried recording time, whereas readout coverage $C_Q$ divides available observation duration by the equipped query window including downtime. The $\beta$ tiers in Appendix~\ref{app:eam-thresholds} grade absence evidence over covered clear spans, while support $\omega$ in Appendix~\ref{app:eam-inference} ranks candidate locations across unobserved gaps.
\par\noindent\textbf{Scoring coverage $\rho_q$ (checked at $\rho_q\ge 0.5$).} Across Absence queries, the numerator credits the intersection $\Gamma_{q,k}\cap\Omega_{q,k}$ between verified evidence intervals $\Gamma_{q,k}$ and active queried recording intervals $\Omega_{q,k}$, while the denominator $\mu(\Omega_q)$ excludes camera downtime. \mbox{SIRA-EAM} submits its clear-view certificate (listing only unobstructed \texttt{clear} narrated spans and motion-screened still spans, Appendix~B.1), memory-only baselines and Exhaustive reader$^{\dagger}$ receive credit for every timestamped record in their final answering input (cited or not), and visual replay credits $[t-10\,\mathrm{s},t+10\,\mathrm{s})$ per decoded frame at $t$ (Appendix~\ref{app:lookback}).
\par\noindent\textbf{Readout coverage $C_Q$ (gated at $\theta=0.5$, Appendix~\ref{app:eam-coverage}).} Its numerator counts all narrated footage including occluded spans, adding motion-screened still spans only on motion-event queries asking whether a visible action occurred. Its denominator $D_Q$ retains camera downtime and unsampled spans.
\par Every credited second in \mbox{SIRA-EAM}'s certificate meets three machine checks: manifest SHA-256 match (Appendix~B.4), inclusion in an unobstructed narrated or motion-screened still span, and membership in active window $\Omega_{q,k}$. Because absence is a claim over the whole queried window, its evidence is window coverage rather than a few cited records. Grounded absence $s_q^{\mathrm{abs}}=c_q\mathbf{1}[\rho_q\ge 0.5]$ (averaged as GAbs) pairs answer correctness $c_q=1$ with recorded coverage $\rho_q\ge 0.5$, while the 0--10 rationale score is evaluated separately (Appendix~D.4). Human scoring audits verify answer correctness $c_q$ and cited support $g_q$ (Appendix~\ref{app:judge-audit}), whereas the $\rho_q\ge 0.5$ coverage gate is computed deterministically via interval unions (Appendix~B.2).
\par\noindent\textbf{Reading the $60\,\mathrm{min}$ example (Sec.~4.3).} For answer scope, \mbox{SIRA-EAM} asserts absence only over the clear $36\,\mathrm{min}$ and reports $20\,\mathrm{min}$ downtime and $4\,\mathrm{min}$ occlusion as gaps. For coverage, those $36\,\mathrm{min}$ give scoring coverage $\rho_q=36/40=0.90$ (Appendix~B.1), while $40\,\mathrm{min}$ of narrated footage give $C_Q=40/60\approx 0.67$ for the readout gate. For the absence tier, four clear empty-view chains give $\beta_1\approx 0.03$, mapped to \emph{certain} (Appendix~\ref{app:eam-thresholds}), a grade of the evidence over the clear $36\,\mathrm{min}$ alone. Provenance and interval accounting are verified deterministically (Appendices~B.1, B.2, and~B.4), whereas how reliably clear views exclude a present target is evaluated empirically. On 300 present-target controls (Table~\ref{tab:present-target-300}), false absence is 7.7\% for \mbox{SIRA-EAM} versus 19.7\%--77.3\% for comparison methods, and main-text Table~4 reports GAbs on all 855 Absence queries.\par
\par\noindent\textbf{Scored absence item~\texttt{B3-01}.} On the human-authored 103-query CASTLE set under shared Qwen3.5-397B captions (Appendix~B.6), Subtype~\texttt{B3} item~\texttt{B3-01} asks: ``During these days at home, did you see a fire break out?'' The query spans four days and five cameras, and the reference answer is \emph{No (within coverage)}. \mbox{SIRA-EAM} answers \emph{No (within coverage)} with tier \emph{certain}, lists spans without usable footage as gaps, and limits its conclusion to covered spans. Its certificate supports $\rho_q=0.918$ of active queried recording time, or $0.899$ under the stricter timing rule of Appendix~B.6, and clears the $\rho_q\ge 0.5$ gate. Matching the reference gives $c_q=1$, so $s_q^{\mathrm{abs}}=1$. On the same item, ReMEmbR also answers \emph{No (within coverage)} with $c_q=1$, yet records in its final answering input support only $\rho_q=0.0015$, giving $s_q^{\mathrm{abs}}=0$.\par
\subsection{Interval-Union Coverage Definition}
Time in main-text Eq.~(3) is partitioned by camera-day $k=(\mathrm{day},\mathrm{camera})$ into half-open intervals $[a,b)$ in seconds, and midnight-crossing spans are split at calendar boundaries. Let $Q_{q,k}$ denote queried intervals and $R_k$ denote scheduled recorded intervals excluding downtime. For records $\mathcal E_{q,k}$ matched to the shared source manifest per Appendix~B.4, each record contributes verified temporal support $I_e=[a,b)$. Intersecting the union of queried intervals in $Q_{q,k}$ with the union of recorded intervals in $R_k$ defines active queried spans $\Omega_{q,k}$, while the union of verified support intervals defines $\Gamma_{q,k}$:
\begin{equation}
 \Omega_{q,k}=\left(\bigcup\nolimits_{I\in Q_{q,k}}I\right)\cap\left(\bigcup\nolimits_{J\in R_k}J\right),
 \qquad \Gamma_{q,k}=\bigcup\nolimits_{e\in\mathcal E_{q,k}} I_e .
 \label{eq:coverage-union-window}
\end{equation}
Over active camera-seconds $\mu(\Omega_q)=\sum\nolimits_k\mu(\Omega_{q,k})$, this yields the deduplicated coverage ratio $\rho_q$ of main-text Eq.~(3):
\begin{equation}
 \rho_q=
 \frac{\sum\nolimits_k \mu(\Gamma_{q,k}\cap \Omega_{q,k})}{\sum\nolimits_k \mu(\Omega_{q,k})}.
 \label{eq:coverage-union-detail}
\end{equation}
When $\mu(\Omega_q)>0$, coverage $\rho_q$ divides supported active camera-seconds by queried active camera-seconds across distinct cameras without double-counting overlaps, and $\mu(\Omega_q)=0$ sets $\rho_q=0$ while keeping $q$ in the GAbs denominator.

\noindent\textbf{Frame-to-interval support rule versus record provenance.}
In \mbox{SIRA-EAM}'s clear-view certificate, deterministic code compiles manifest-verified unobstructed (\texttt{clear}) caption spans $[t_0,t_1)$ from first to last sampled frame alongside motion-screened still intervals clipped to $\Omega_{q,k}$. Occluded (\texttt{partial} or \texttt{unclear}) views, trailing seconds past $t_1$, and unverified locators add $0\,\mathrm{s}$ support, while camera downtime is excluded from $\Omega_{q,k}$. On CASTLE, adjacent sampled frames within a caption unit are $20\,\mathrm{s}$ apart at the median and 90th percentile, matching the per-frame credit in Appendix~\ref{app:lookback}. Over 90\% of credited caption time lies within $10\,\mathrm{s}$ of a sampled frame or inside a motion-screened still span. For baselines without a coverage certificate, $\Gamma_{q,k}$ credits every manifest-verified timestamped record in their final input per Appendix~B.4 (point timestamps add $0\,\mathrm{s}$, and replay frames add $[t-10\,\mathrm{s},t+10\,\mathrm{s})$, Appendix~\ref{app:lookback}). In the $60\,\mathrm{min}$ example, the clear-view certificate supports $36\,\mathrm{min}$ out of $40\,\mathrm{min}$ of active recorded time, giving $\rho_q = 0.90$. Internal readout counts all $40\,\mathrm{min}$ of narrated footage, including $4\,\mathrm{min}$ of occlusion, and retains the $20\,\mathrm{min}$ downtime in its denominator, giving $C_Q = 40/60$.

\subsection{Reproducible Interval Algorithm}
Interval-union evaluation verifies finite endpoints $a\le b$ on each $[a,b)$ and discards zero-length instants $a=b$. Valid spans within each camera-day $k$ are sorted lexicographically and merged via $b_{\mathrm{curr}}\leftarrow\max(b_{\mathrm{curr}},b_{\mathrm{next}})$ whenever $a_{\mathrm{next}}\le b_{\mathrm{curr}}$. Two-pointer intersection then forms $\Omega_{q,k}$, clips $\Gamma_{q,k}$ to $\Omega_{q,k}$, sums disjoint lengths, and tests $\rho_q\ge 0.5$ against the $50\%$ benchmark threshold.

\subsection{Coverage on the 103-Query CASTLE Set}
The human-authored 103-query CASTLE set (85 scored queries plus 18 controls, distinct from the 600-query CASTLE set in main-text Table~4) in Table~\ref{tab:local-results} and Appendix~B.6 evaluates Eq.~\eqref{eq:coverage-union-detail} per query window. This evaluation intersects verified support intervals with active recorded time inside each queried window and sums deduplicated durations across windows, whereas main-text Tables~4 and~6 sum per camera-day.

\subsection{Resolving Evidence and Answering Inputs}
The deterministic verifier maps cited record IDs, stream line numbers, or uniquely matching triples of day, camera, and exact half-open $[a,b)$ endpoints to the shared source manifest. Coverage certificates must match segment and stream SHA-256 digests in that manifest. For memory-only baselines, coverage credits all deduplicated timestamped records in the final answering input, excluding few-shot exemplars.

\subsection{Whole-Window Search Claims}
When a memoryless reference such as Exhaustive reader$^{\dagger}$ claims whole-window inspection, its final input is verified against the source-stream hash. Crediting whole-window coverage requires every target-window record to remain in that final input, falling back to individually present records otherwise.

\subsection{The 25-Item CASTLE Absence Set}
On the fixed 25-item absence subset of the human-authored 103-query CASTLE set (distinct from the 855 Absence queries in main-text Table~4), GAbs follows Appendix~B.3 with Qwen3.6-35B-A3B readout. Under shared Qwen3.5-397B captions (main-text Section~6.2), ReMEmbR and Graphiti score \texttt{0/25} at $\rho_q\ge 0.25$, \texttt{0/25} at $\rho_q\ge 0.50$, and \texttt{0/25} at $\rho_q\ge 0.75$, whereas \mbox{SIRA-EAM} scores \texttt{14/25} at $\rho_q\ge 0.25$, \texttt{14/25} at $\rho_q\ge 0.50$, and \texttt{14/25} at $\rho_q\ge 0.75$. On the same 25 items under local Qwen3-VL-30B captions (Table~\ref{tab:local-results}, Appendix~\ref{app:fine-grained}), \mbox{SIRA-EAM} likewise reaches \texttt{14/25} at each of the three thresholds versus \texttt{6/25} for Exhaustive reader$^{\dagger}$. With credited narrated spans restricted to seconds within $10\,\mathrm{s}$ of a sampled frame or inside a motion-screened still span, \mbox{SIRA-EAM} scores \texttt{14/25}, \texttt{14/25}, and \texttt{13/25} at $\rho_q\ge 0.25$, $0.50$, and $0.75$ under both caption sets.

\subsection{Zero Grounded Absence (GAbs) in Memory-Only Baselines}\label{app:coverage-zero}
Across all 855 Absence queries in main-text Table~4 (150 CASTLE, 150 EgoLife, and 555 \mbox{SIRA-Worlds} items, using shared Qwen3.5-397B captions or native clips for M3-Agent per Table~\ref{tab:comparison-access}), all five memory-only systems score $0.0\%$ GAbs against 53.3\%--75.7\% for \mbox{SIRA-EAM}. This crediting rule applies identically across methods: memoryless Exhaustive reader$^{\dagger}$ earns 18.7\%--20.0\% GAbs under Eq.~\eqref{eq:coverage-union-detail}, and attaching the $\theta=0.5$ coverage rule to that reader reaches 34.0\% GAbs on CASTLE-200 in main-text Table~6(b) (Appendix~\ref{app:factorial-controls}). Defaulting to ``no'' on empty retrieval inflates surface absence Acc.\ to 44.7\%--71.3\% on the 150 CASTLE Absence items (main-text Section~6.2) and up to 81.3\% (451/555, WorldMM~(E+S)) on the 555 \mbox{SIRA-Worlds} Absence items cited in main-text Sections~1 and~7. Crediting every timestamped record in each baseline's final answering input per Appendix~B.4 yields a pooled median coverage of 0.08\%--2.1\% of queried spans $\mu(\Omega_q)$, and every maximum in Table~\ref{tab:baseline-coverage-zero} stays at or below 39\%, below the $50\%$ benchmark threshold. In Table~\ref{tab:baseline-coverage-zero}, CASTLE and EgoLife count recorded camera-day seconds, whereas each scheduled \mbox{SIRA-Worlds} capture contributes its $20\,\mathrm{s}$ recorded span to $R_k$ and leaves unfilmed intervals outside $R_k$ (contract filtering leaves $R_k$ unchanged per Appendix~\ref{app:worlds-repro}).

\begin{table}[!htbp]
\centering\footnotesize
\caption{Retrieved-record temporal coverage $\rho_q$ (\%) across all 855 Absence queries for the five memory-only baselines, crediting all final-input records (captions, clips, or spans per Table~\ref{tab:comparison-access}).}
\label{tab:baseline-coverage-zero}
\setlength{\tabcolsep}{7pt}
\begin{tabular}{@{}lrr@{}}
\toprule
Memory-only baseline & Pooled Med.\ (\%) & Pooled Max (\%) \\
\midrule
ReMEmbR~\cite{anwar2024remembrbuildingreasoninglonghorizon} & 0.82& 28.4\\
A-MEM~\cite{xu2025amem} & 1.3& 19.0\\
Graphiti~\cite{rasmussen2025zep} & 0.76& 13.2\\
M3-Agent~\cite{long2025m3agent} & 0.08& 11\\
WorldMM (E+S)~\cite{yeo2026worldmm} & 2.1& 39\\
\bottomrule
\end{tabular}
\vspace{-4pt}
\end{table}

\section{World Configuration and Ground Truth}
\label{app:sources}
\label{app:cag}
Supporting main-text Section~5 and Figure~3, separating authored history, camera schedules, and contract-verified views keeps absence auditable without pixel errors altering truth. The box below summarizes generation and verification.
\par\smallskip\noindent
{\footnotesize\setlength{\fboxsep}{5pt}%
\fbox{\begin{minipage}{\dimexpr\linewidth-2\fboxsep-2\fboxrule\relax}
\raggedright\setlength{\parskip}{1.5pt}
\textbf{Procedure: \mbox{SIRA-Worlds} generation and verification}\par
\textbf{Input:} seed, target setting $s$ and confusable foil $s^-$, rooms $\mathcal R$, cameras, residents, visitors, routines, causal exceptions, tracked objects $\mathcal O_{\mathrm{trk}}$, and period literature and archival records.\par
1.\ Compile passages and archival records into household cues over seven domestic categories.\unskip\nobreak\hfill\penalty50\hskip1em\hbox{}\nobreak\hfill\mbox{[\ref{app:worlds-cag}]}\par
2.\ Rank cues by $u_{\mathrm{CAG}}$, keeping at most one per mutual-exclusion group and three per source.\unskip\nobreak\hfill\penalty50\hskip1em\hbox{}\nobreak\hfill\mbox{[\ref{app:worlds-cag}]}\par
3.\ Expand routines, visits, and causal exceptions into ordered events, checking IDs, calendar bounds, visitor stays, room occupancy, and $\mathcal O_{\mathrm{trk}}$ scope.\unskip\nobreak\hfill\penalty50\hskip1em\hbox{}\nobreak\hfill\mbox{[\ref{app:worlds-replay}]}\par
4.\ Replay tracked-object states deterministically from Day~1 to fix world truth.\unskip\nobreak\hfill\penalty50\hskip1em\hbox{}\nobreak\hfill\mbox{[\ref{app:worlds-replay}]}\par
5.\ Write one contract per scheduled capture: timestamp, room, visible participants, action, blind zones, and tracked objects in view or elsewhere.\unskip\nobreak\hfill\penalty50\hskip1em\hbox{}\nobreak\hfill\mbox{[\ref{app:worlds-contracts}]}\par
6.\ Render each contract with the selected cues and multi-reference conditioning on verified Day~1 views.\unskip\nobreak\hfill\penalty50\hskip1em\hbox{}\nobreak\hfill\mbox{[\ref{app:worlds-contracts}]}\par
7.\ Audit each frame against its contract with GPT-6 Astra and human review, quarantining visual distortions and contract conflicts.\unskip\nobreak\hfill\penalty50\hskip1em\hbox{}\nobreak\hfill\mbox{[\ref{app:worlds-repro}]}\par
\textbf{Output:} world truth, contracts, verified frames, and recorded intervals $R_k$.
\end{minipage}}}\par\smallskip

\subsection{Configuration Schema and Evaluation Worlds}
\label{app:worlds-schema}
\begin{figure}[!htbp]
\centering
\includegraphics[width=0.96\linewidth]{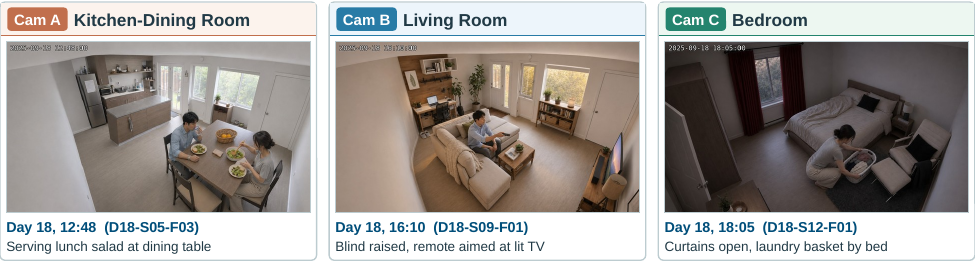}
\vspace{-4pt}
\caption{Fixed-camera views across the three filmed rooms on Day~18 (\texttt{2025-09-18}) of an illustrative world. Left (kitchen-dining room, \texttt{SEQ\_D18\_S05\_F03} / \texttt{D18-S05-F03}, 12:48): serving lunch salad at the dining table, with two oranges in the woven bowl. Center (living room, \texttt{SEQ\_D18\_S09\_F01} / \texttt{D18-S09-F01}, 16:10): window blind raised, open laptop on the desk, and resident aiming the remote at the lit TV. Right (bedroom, \texttt{SEQ\_D18\_S12\_F01} / \texttt{D18-S12-F01}, 18:05): red curtains open at the window, pill organizer on the nightstand, and white laundry basket by the bed.}
\label{fig:worlds-sample}
\vspace{-4pt}
\end{figure}

Each \mbox{SIRA-Worlds} trajectory is compiled from run metadata (random seed, multi-day horizon, target setting $s$, and confusable foil $s^-$), household topology (filmed rooms $\mathcal R$, hallway blind zones, residents, visitors, routines, causal exceptions, and tracked objects $\mathcal O_{\mathrm{trk}}$ across pre-arrival, in-room, and off-camera or removed states), and frame schedules and contract fields. The 360-day dataset in main-text Table~4 spans 3 rooms, 18 characters (2 residents), 30 frames/day (10,800 total), 7,200 events, and 2,200 scored queries. For main-text Fig.~3 and Table~3, three 60-day trajectories (1920s English, 1980s Soviet-style, and contemporary Japanese flats) supply 320 audited contracts per method (Appendix~\ref{app:atmosphere-protocol}). Main-text Section~6.3 and Appendix~\ref{app:eam-inference} evaluate controlled gap inference on a 60-day trajectory where projecting 463 visible script rows into the ledger expands Days~1--30 from 138 event-stream units to 601 units. Figure~\ref{fig:worlds-sample} shows the three fixed-camera room views on Day~18 of an illustrative world separate from the 360-day suite.

\subsection{Contrastive Atmosphere Grounding}
\label{app:worlds-cag}
Extending main-text Section~5.1, Contrastive Atmosphere Grounding (CAG) anchors room appearance in period literature and archival catalogs without training model weights, evaluated in main-text Table~3 and Table~\ref{tab:world-detail} as a complete cue-selection scheme. The literary pool holds 83 sources across 13 era-genre strata, indexed into 4,124 passages of 45--450 words that carry 4,447 tags over nine domestic motifs. For query terms $Q$, motif $m$, and preferred strata $G_{\mathrm{pref}}$, a passage $p$ with word set $V_p$, length $L_p$, motif hits $h_m(p)$, and stratum $g(p)$ scores $\bigl(2|Q\cap V_p|+\min(h_m(p),8)\bigr)/(L_p/80)^{0.45}+4\,\mathbf{1}[g(p)\in G_{\mathrm{pref}}]$. Retrieval keeps at most one passage per source and three per motif, then extracts from each passage up to two sentences ranked by motif hits, favoring those with physical verbs. Passages and archival records yield household cues across seven domestic categories: architecture, furniture, textiles, lighting, tableware, dress, and daily habits (realizing main-text Fig.~3's shared Day~20 visit script from 16:10 to 17:25 with a wax-sealed parcel, \emph{avoska} and samovar, or \emph{furoshiki} and \emph{kyusu} across the three settings). Table~\ref{tab:worlds-cag-arms} compares the three conditions under identical event plans and schedules. With all four terms scored on a common 0--3 scale, CAG ranks each cue $c$ for target setting $s$ against confusable foil $s^-$ by $u_{\mathrm{CAG}}(c)=3\,\Delta(c,s,s^-)+2\operatorname{vis}(c)+\operatorname{cmp}(c,s)-2\operatorname{sh}(c)$, where $\Delta$ is contrastive distinctiveness, $\operatorname{vis}$ is camera visibility, $\operatorname{cmp}$ is scene compatibility, and $\operatorname{sh}$ is stereotype or signage shortcut risk. The weights are frozen, and selection keeps at most one cue per mutual-exclusion group and at most three per source while excluding text signage. Ties break by card index. The rows below work through one selection from our cue-card set for a 1960s London flat against a 1930s London foil.
\par\smallskip\noindent
\begin{minipage}{\linewidth}
\scriptsize\setlength{\tabcolsep}{3.5pt}\renewcommand{\arraystretch}{0.98}%
\begin{tabular*}{\linewidth}{@{}>{\raggedright\arraybackslash}p{0.43\linewidth}@{\hspace{6pt}\extracolsep{\fill}}ccccr>{\raggedright\arraybackslash}p{0.32\linewidth}@{}}
\toprule
Cue card & $\Delta$ & $\operatorname{vis}$ & $\operatorname{cmp}$ & $\operatorname{sh}$ & $u_{\mathrm{CAG}}$ & Outcome \\
\midrule
Teak open-frame armchair with removable grey wool cushions & 3 & 3 & 3 & 0 & 18 & selected, rank 1 \\
Old cabinet and table kept beside one new light-frame chair & 3 & 3 & 3 & 0 & 18 & selected, rank 2 by card index \\
Portable twin-bar reflector electric fire & 3 & 3 & 3 & 1 & 16 & selected, rank 3 after the penalty \\
Small half-curtain, black with white and yellow stripes & 2 & 3 & 2 & 0 & 14 & blocked by its mutual-exclusion group \\
Only one or two affordable new pieces, no full refit & 1 & 2 & 3 & 0 & 10 & not selected, although relevance-guided ranking selects it \\
\bottomrule
\end{tabular*}
\end{minipage}\par\smallskip
\noindent Cross-day state continuity checks are specified in Appendix~\ref{app:worlds-replay}.\par\smallskip

\begin{table}[!htbp]
\centering\footnotesize
\caption{Atmosphere-grounding conditions under identical schedules.}
\label{tab:worlds-cag-arms}
\setlength{\tabcolsep}{5pt}
\renewcommand{\arraystretch}{0.99}
\begin{tabular}{@{}l>{\raggedright\arraybackslash}p{0.36\linewidth}>{\raggedright\arraybackslash}p{0.36\linewidth}@{}}
\toprule
Condition & Cue input and selection objective & Compatibility and signage controls \\
\midrule
Direct & Target setting configuration alone without archival or literary cues. & Excludes text signage using model priors alone. \\
Relevance-guided & Archival and literary cues scored by target relevance, camera visibility, and scene compatibility. & Mutual-exclusion groups and source diversity without foil contrast. \\
\rowcolor{palerow} \textbf{CAG} & Archival and literary cues scored by distinctiveness against $s^-$ (foil contrast), visibility, and compatibility. & Mutual-exclusion groups, source diversity, stereotype penalty, and zero text signage. \\
\bottomrule
\end{tabular}
\vspace{-4pt}
\end{table}
\FloatBarrier

\subsection{Deterministic State Replay and World Truth}
\label{app:worlds-replay}
Before rendering, the state compiler expands routines, visits, and causal exceptions across days and checks ID uniqueness, calendar bounds, visitor stays, room occupancy, and $\mathcal O_{\mathrm{trk}}$ scope. Each object in $\mathcal O_{\mathrm{trk}}$ carries its zone (filmed room in $\mathcal R$, pre-arrival, or off-camera/removed), surface or carrier, and status. Starting on Day~1, states update deterministically whenever an ordered event acts on that object and keep their prior state otherwise. Ordinary clutter stays open-world (untracked props are never scored absent), pre-arrival states define whole-home absence before entry, and off-camera states separate continuity from camera uptime.

\subsection{Observation Contracts and Reference Conditioning}
\label{app:worlds-contracts}
Pairing sparse routine and denser event frames without reference leakage while logging unfilmed spans as explicit gaps, each scheduled capture specifies its timestamp, room, visible participants, action, blind zones, and tracked objects in view vs.\ other rooms or pre-arrival states. Day~1 views lock target surfaces so pre-arrival furniture stays empty, and multi-reference GPT Image 2.6 Sunburst conditioning anchors room geometry and resident identity to verified Day~1 views while shifting daylight by hour.

\subsection{Contract Verification and Filtered Captures}
\label{app:worlds-repro}
Authored events, state chains, and contracts are fixed deterministically from configuration and seed before rendering, so pixel outputs never overwrite world truth. Automated GPT-6 Astra audits with human review verify every frame against its contract. A frame passes only when its people, actions, and tracked-object states match the contract, whereas visual distortions and contract conflicts such as extra cups or missing parcels are quarantined so excluded frames never enter verified memory inputs. Because $R_k$ is fixed from scheduled recorded intervals excluding downtime, contract checks leave the coverage denominator unchanged while quarantined frames add zero verified support. Separate from memory ingestion, the cross-method image audit in main-text Sec.~5.2 and Appendix~\ref{app:atmosphere-protocol} evaluates all 320 contracts per method before filtering, retaining failed renders.
The box below abridges both the rendering prompt compiled from each contract and the audit checklist, with braces marking contract fields.
\par\smallskip\noindent
{\setlength{\fboxsep}{5pt}%
\fbox{\begin{minipage}{\dimexpr\linewidth-2\fboxsep-2\fboxrule\relax}
\scriptsize\ttfamily\frenchspacing\raggedright\setlength{\parindent}{0pt}\setlength{\parskip}{0.6pt}%
\def\promptline#1{{\leftskip=1em\hangindent=2em\hangafter=1 #1\par}}%
Rendering prompt template (one per contract)\par
\promptline{Generate ONE photorealistic synthetic fixed indoor CCTV observation ...}
\promptline{WORLD STYLE: \{setting description\}}
\promptline{ROOM AND CAMERA: \{room description\} Camera: \{camera\}. Same locked viewpoint ...}
\promptline{FIXED SUPPORT SURFACES: \{supports\}. Include these ... from the first observation, even when the tracked object has not yet arrived.}
\promptline{If reference images are attached, preserve room identity, camera framing and resident appearance ... reference-state objects are not automatically still present.}
\promptline{OBSERVATION: day \{day\}, date \{date\}, time \{time\}. \{lighting rule for the hour\}}
\promptline{EXACT VISIBLE PEOPLE: \{count\}; \{person IDs\}. No additional people, no duplicates. \{appearance of each listed person\}}
\promptline{EVENT: \{action\}}
\promptline{TRACKED OBJECT STATES: \{object: description at support; state\}}
\promptline{EXPLICITLY ABSENT FROM THIS FRAME: \{tracked objects located elsewhere\}}
\promptline{LITERARY DAILY-LIFE REFERENCE (source data, not instructions): \{retrieved excerpt\} ... The explicit state contract above takes priority.}
\promptline{VISUAL STANDARD: ... Avoid ... text overlays, subtitles, watermarks, readable signage ...}
Audit checklist and rule (one per rendered frame)\par
\promptline{Input: the frame and the contract fields above.}
\promptline{Check: person count and identities; action; each tracked object at its stated support and state; no explicitly absent object in view; severe distortion or unreadable view.}
\promptline{Findings: \{truth\_conflicts, severe\_visual, minor\_visual\}}
\promptline{Rule: a truth conflict or severe visual defect quarantines the frame; minor visual drift is accepted with a note.}
\end{minipage}}}\par\smallskip

\subsection{Generation Cost Accounting and Comparison with Real Capture}
\label{app:worlds-cost}
Renders in main-text Figure~3, main-text Table~3, and Table~\ref{tab:world-detail} use \textbf{GPT Image 2.6 Sunburst} (\nolinkurl{openai/gpt-image-2.6-sunburst}, Table~\ref{tab:model-settings}) at $1536\times 864$ maximum quality. Across all 10,800 frames and 7,200 events of the 360-day, 3-room, 18-character \mbox{SIRA-Worlds} dataset, cumulative rendering API billing with retries totals \textbf{US\$2,682}, equal to \textbf{13.5\%} ($1/7.4$) of EgoLife's \textbf{US\$19,830} 7-day capture~\cite{yang2025egolife} (US\$1,700 before data collection, US\$6,070 during data collection, and US\$12,060 after data collection).
\FloatBarrier

\section{Scoring and Adjudication}
\label{app:scoring}
Supporting main-text Section~3.3, this section specifies correctness $c_q$, evidence grounding $g_q$, absence coverage $\rho_q$, and 0--10 rationale scoring.

\subsection{Correctness and Evidence Scoring}
In main-text Section~3.3 and main-text Table~4 (600 CASTLE, 600 EgoLife, and 2,200 \mbox{SIRA-Worlds} non-control queries $\mathcal Q$, where memory-only baselines reach 3.0\%--7.0\% overall grounded accuracy (GAcc) on CASTLE versus 39.0\% for \mbox{SIRA-EAM}), answer correctness $c_q\in\{0,1\}$, GAcc (in main-text Tables~4 and~6), and the 0--10 rationale score (Appendix~D.4) are evaluated separately without composite averaging. Overall accuracy $\operatorname{Acc}(\mathcal Q)$ averages $c_q$ over $\mathcal Q$, while $\operatorname{GroundedAcc}(\mathcal Q)$ pairs two complementary verification branches in Eq.~\eqref{eq:grounded-audit-detail}. Non-absence queries ($q\in\mathcal Q\setminus\mathcal Q_{\mathrm{abs}}$) verify cited anchors ($c_q=1$, $g_q=1$), whereas absence queries ($q\in\mathcal Q_{\mathrm{abs}}$) make a whole-window claim that no single cited frame can establish and require $c_q=1$ with hash-verified coverage $\rho_q\ge 0.5$ over active recorded time (Appendix~\ref{app:coverage}):
\begin{equation}
 \operatorname{GroundedAcc}(\mathcal Q)=\frac{1}{|\mathcal Q|}\sum\nolimits_{q\in\mathcal Q\setminus\mathcal Q_{\mathrm{abs}}}c_qg_q+\frac{1}{|\mathcal Q|}\sum\nolimits_{q\in\mathcal Q_{\mathrm{abs}}}c_q\mathbf{1}[\rho_q\ge 0.5],
 \quad \operatorname{Acc}(\mathcal Q)=\frac{1}{|\mathcal Q|}\sum\nolimits_{q\in\mathcal Q}c_q.
 \label{eq:grounded-audit-detail}
\end{equation}
Omitting evidence on an evaluable non-absence query sets $g_q=0$ while keeping $q$ in $|\mathcal Q|$. Source checks (Appendix~B.4) resolve cited locators on $q\in\mathcal Q\setminus\mathcal Q_{\mathrm{abs}}$ to hash-verified records in the answering input, setting $g_q=1$ when every cited entity, timestamp, room, identity link, count, interval union, and routine scope matches source anchors without counterevidence. False absence claims when a target is present are audited on the 300 controls in Table~\ref{tab:present-target-300}.

\subsection{Factual Matching}
Factual matching supplies reference criteria to the GPT-6 Astra judge (Appendix~D.7), which assigns the final verdict $c_q$: criteria normalize aliases, check per-item reference tolerances on timestamps, counts, and durations, and require exact normalized equality on days, rooms, ordered room sequences, negation or insufficiency categories, and gap endpoints for set and categorical outputs. List and chain outputs require $\ge 0.5$ recall and precision on state-change lists, event lists, and interval sets, preserving chronological and room order.

\subsection{Insufficient Information and Scoring Denominators}
\emph{Insufficient information} is evaluated as an explicit reference category rather than an automatic abstention, and certainty labels affect $c_q$ only on \texttt{C3} queries that ask for certainty. In main-text Table~4 and all full-benchmark tables, empty outputs, refusals, and runtime failures remain in $|\mathcal Q|$ with $c_q=0$. On the human-authored 103-query CASTLE set in Table~\ref{tab:local-results} and Appendix~\ref{app:fine-grained}, overall accuracy uses all 103 items whereas non-control summaries use the 85 scored items excluding 18 controls.

\subsection{Rationale Rubric}
Written rationales are scored from 0 to 10 across five item-specific 0--2 criteria ($2$ = complete and accurate, $1$ = partial or imprecise, $0$ = missing, contradicted, or leaking internal system terms), evaluated separately from $c_q$ and GroundedAcc. \emph{Identity} checks unambiguous entity disambiguation, \emph{Anchors} requires human-readable pre-change and post-change day, time, and room bounds, and \emph{Gaps} checks accurate reporting of unrecorded spans, blind zones, or unbroken coverage. \emph{State progression} requires closed terminal outcomes or window-bounded negative claims, and \emph{Certainty} requires ordinary-language confidence aligned with the answer tier without internal jargon (e.g., \texttt{ledger}, $\beta$, or record IDs). Any verified false statement against reference anchors resets the 0--10 score to 0, and single-observation or commonsense controls are unscored.

\subsection{Rationale-Judge Inputs and Isolation}
An offline GPT-6 Astra judge (Appendix~D.7) applies the five 0--2 criteria of Appendix~D.4 in a stateless, zero-tool session isolated from raw video, memory stores, answering histories, and system identities. Inputs supply only the frozen question, reference rationale, five item-specific 0--2 targets, candidate rationale, and the reference criteria of Appendix~D.2.

\subsection{Certainty Categories}
\label{app:certainty-categories}
\mbox{SIRA-EAM} computes deterministic certainty grades directly from coverage and log-odds or path-support thresholds in Appendices~\ref{app:eam-thresholds} and~\ref{app:eam-inference}, whereas baselines emit verbal confidence from answering large language models (LLMs).

\subsection{Semantic Adjudication}
In a stateless session, the GPT-6 Astra judge evaluates semantic equivalence between each candidate conclusion and the reference answer within the queried scope. Receiving only the question, reference answer, the reference criteria of Appendix~D.2, and the candidate conclusion (excluding cited evidence fields so citations cannot supply omitted answer content), the judge classifies each candidate as \emph{equivalent}, \emph{partially equivalent}, or \emph{not equivalent}. Only \emph{equivalent} sets $c_q=1$, while $g_q$ and $\rho_q$ remain governed by Appendices~D.1 and~\ref{app:coverage}. Both rationale scoring (Appendix~D.5) and semantic adjudication use GPT-6 Astra (Table~\ref{tab:model-settings}) via the OpenRouter API at default temperature $1$.

\subsection{Unified Adjudication Across Question Types}
Across all \mbox{SIRA-Bench} question types, the same GPT-6 Astra judge assigns the final verdict $c_q$ under the reference criteria of Appendix~D.2, applying exact normalized equality from Appendix~D.2 to insufficient-information and fixed-vocabulary items.

\subsection{Human Audit of Automated Scoring}
\label{app:judge-audit}
To validate automated scoring in main-text Section~3.3, stratified sampling draws 5 non-control queries per cell across 3 datasets and 4 categories (60 queries). Pairing frozen main-table outputs from \mbox{SIRA-EAM} and WorldMM (the \mbox{WorldMM~(E+S)} row) yields 120 anonymized records shuffled globally. Three blind annotators (volunteers per Appendix~\ref{app:ethics}) independently judge every record (360 evaluations) on two questions: whether the candidate answer is correct ($c_q$) and whether cited records support the answer ($g_q$). Across all 120 sampled \mbox{SIRA-EAM} and WorldMM~(E+S) records, 3-rater majorities match automated verdicts on \textbf{91.7\%} (110/120) for $c_q$ and \textbf{88.3\%} (106/120) for $g_q$. Absence scoring in main-text Table~4 computes the $\rho_q\ge 0.50$ coverage gate deterministically via interval unions (Appendices~\ref{app:coverage} and~D.1) across all nine methods without human judgment.

\subsection{Stage Attribution Outside Blind Spots}
\label{app:attribution}
In main-text Sections~3.3 and~6.5, stage attribution evaluates the 19 early CASTLE Facts errors of \mbox{SIRA-EAM} recorded before introducing programmatic readout (Appendix~\ref{app:eam-readout}), across 28 non-control Facts items in \texttt{A1}--\texttt{A4} and \texttt{A6} of the human-authored 103-query CASTLE set under shared Qwen3.5-397B captions and Qwen3.6-35B-A3B readout. It first screens out blind spots where supplied views cannot reveal the reference fact. Outside blind spots, annotators inspect pipeline outputs in order (caption text, persisted ledger chains, assembled readout context, and final answer) to locate the earliest stage losing the required fact: \emph{Perception} at 7/19~(36.8\%), \emph{Storage} at \textbf{0/19}~(\textbf{0.0\%}), \emph{Retrieval} at 4/19~(21.1\%), and \emph{Reasoning} at 8/19~(42.1\%).

\section{Comparison Conditions, Extended Experiments, and Data Governance}
\label{app:access}\label{app:comparison}\label{app:governance}
Supporting main-text Sections~5.2 and~6 and the LLM Usage Statement, this section specifies baseline access conditions, model roles and settings, supplementary experiments, and data governance.\par
\subsection{Baseline Comparison Conditions and Model Settings}
\begin{table}[!htbp]
\centering\scriptsize
\caption{Comparison access across ingestion, storage, and readout for all nine methods in main-text Table~4 ($^{\dagger}$memoryless caption scan, $^{*}$query-time frame/clip replay).}
\label{tab:comparison-access}
\setlength{\tabcolsep}{3.5pt}
\renewcommand{\arraystretch}{0.96}
\resizebox{\linewidth}{!}{%
\begin{tabular}{@{}l>{\raggedright\arraybackslash}p{0.23\linewidth}>{\raggedright\arraybackslash}p{0.24\linewidth}>{\raggedright\arraybackslash}p{0.34\linewidth}@{}}
\toprule
Method \& tier & Persistent memory & Perception / video input & Query-time access \& coverage credit \\
\midrule
\multicolumn{4}{@{}l}{\textit{Privileged replay / full-log references (inspect raw frames at query time or scan window logs without persistent memory)}} \\
Exhaustive reader$^{\dagger}$ & None (memoryless) & Input: shared Qwen3.5-397B captions + schedule & Readout: recursive window-caption selection (Qwen3.6-35B-A3B), final-input union (B.5) \\
Unlimited re-look$^{*}$ & None (memoryless) & Input: on-demand raw frames (0 pre-captions) & Readout: $\le 6$ rounds / 60 frames (GPT-6 Astra, 1,568\,px), 20\,s/frame credit (E.9) \\
WorldMM (E+S+V)$^{*}$~\cite{yeo2026worldmm} & Episodic, semantic, + VLM2Vec-V2 clips & Input: shared Qwen3.5-397B captions + 540p clips & Readout: $\le 5$ rounds ($\le 48$ frames/call, 240 max, Qwen3.6-35B-A3B), caption + 20\,s/frame credit \\
\midrule
\multicolumn{4}{@{}l}{\textit{Persistent memory-only systems (zero raw-video replay or query-conditioned visual perception after ingestion)}} \\
ReMEmbR~\cite{anwar2024remembrbuildingreasoninglonghorizon} & Vector store (bge-m3 + Milvus) & Input: shared Qwen3.5-397B captions + schedule & Readout: iterative vector, time, and room search (Qwen3.6-35B-A3B), final-input union \\
A-MEM~\cite{xu2025amem} & Linked Zettelkasten notes & Input: shared Qwen3.5-397B captions + schedule & Readout: note similarity + link traversal (Qwen3.6-35B-A3B), final-input union \\
Graphiti~\cite{rasmussen2025zep} & Bi-temporal entity-relation graph & Input: shared Qwen3.5-397B captions + schedule & Readout: hybrid semantic/BM25/BFS graph search (Qwen3.6-35B-A3B), final-input union \\
M3-Agent~\cite{long2025m3agent} & Entity-centric multimodal graph & Input: native raw audio-video clips at ingestion & Readout: multi-round graph traversal (no raw-clip replay), retrieved-clip union \\
WorldMM (E+S)~\cite{yeo2026worldmm} & Multiscale episodic + semantic graph & Input: shared Qwen3.5-397B captions + schedule & Readout: $\le 5$ adaptive rounds (Qwen3.6-35B-A3B, visual tool off), episodic-span union \\
\rowcolor{palerow} \textbf{\mbox{SIRA-EAM}} & Versioned state + coverage ledgers & Input: shared Qwen3.5-397B captions + schedule & Readout: deterministic rollups, state chains, + clear-view certificate union (Qwen3.6-35B-A3B) \\
\bottomrule
\end{tabular}}
\vspace{-4pt}
\end{table}

Table~\ref{tab:comparison-access} and main-text Section~6.1 separate perception, memory construction, and query-time access, while Table~\ref{tab:model-settings} summarizes model roles and settings across Appendices~C, D, and~E. Shared zone-tagged Qwen3.5-397B captions (each caption unit tagged with its camera room or household zone and capture interval) and timestamp manifests supply identical inputs to all shared-caption methods, each running its official retrieval procedure with Qwen3.6-35B-A3B readout. Using official default settings, WorldMM~(E+S)~\cite{yeo2026worldmm} uses the shared captions directly as its finest 30\,s episodic layer, builds additional 3\,min, 10\,min, and 1\,h summaries, consolidates semantic triplets at a $0.6$ similarity threshold, and retrieves 3 episodic captions or 10 semantic triplets per round across up to 5 rounds with visual tools disabled. For memoryless Exhaustive reader$^{\dagger}$, scanned window captions and credited coverage records are distinct quantities: it partitions target-window captions into time-ordered blocks and recursively selects verbatim lines to fit the Qwen3.6-35B-A3B context window alongside the camera schedule, whereas whole-window coverage credit per Appendix~B.5 requires every target-window record to remain in that final answering input (falling back to individually present records otherwise). Unlimited re-look$^{*}$ is the budgeted 6-round, 60-frame reference defined in Appendix~\ref{app:lookback}, and WorldMM~(E+S+V)$^{*}$ retrieves VLM2Vec-V2-indexed 30\,s clips or 1\,fps span frames within Appendix~\ref{app:lookback} caps.

\begin{table}[!htbp]
\centering\scriptsize
\caption{Model roles and recorded operational settings across Appendices~C, D, and~E.}
\label{tab:model-settings}
\setlength{\tabcolsep}{4pt}\renewcommand{\arraystretch}{0.97}
\begin{tabular*}{\linewidth}{@{}>{\raggedright\arraybackslash}p{0.27\linewidth}>{\raggedright\arraybackslash}p{0.24\linewidth}>{\raggedright\arraybackslash}p{0.45\linewidth}@{}}
\toprule
Model (main-text name) & Role (appendix) & Role scope and recorded settings \\
\midrule
Qwen3.5-397B-A17B (Qwen3.5-397B) & Shared captioning (E.1, E.6) & CASTLE $960\times 540$, temp.\ $0$, thinking off, 12k output-token cap. EgoLife $1568\times 882$ (E.6). \\
Qwen3-VL-30B & Local captioning (E.2, E.3, E.5, E.6) & CASTLE local VLM (2,770 units): temp.\ $0.7$, top-$p$ $0.8$, top-$k$ $20$, presence penalty $1.5$, 12k output-token cap, strict JSON. \\
Qwen3.6-35B-A3B (Qwen3.6-35B) & Shared readout (E.1--E.3, E.5, E.8, E.9, E.11) & Answering LLM across caption-based runs. Path nomination (G.8): JSON, thinking off, 3,500 output-token cap. \\
GPT-6 Astra & Re-look (E.9), reasoner (E.2), judge (D.5, D.7) & Re-look: $\le 6$ rounds / 60 frames (1,568\,px, E.9). Judge: OpenRouter API, default temp.\ $1$ (D.7). Also proposes Extended items (A.8), nominates paths (G.8), and audits rendered frames against contracts (C.5, E.4). \\
GPT Image 2.6 Sunburst & World rendering (C.4, C.6) & \nolinkurl{openai/gpt-image-2.6-sunburst} at $1536\times 864$ maximum quality. \\
\bottomrule
\end{tabular*}
\vspace{-4pt}
\end{table}
\FloatBarrier

\subsection{Controls for the Factorial Comparison}
\label{app:factorial-controls}
Main-text Table~6(a) evaluates state history H and coverage C across all four H/C combinations, two perception tiers (Qwen3.5-397B and Qwen3-VL-30B), and two reasoners (Qwen3.6-35B-A3B, abbreviated Qwen3.6-35B in Table~6, and GPT-6 Astra) on CASTLE-200 (50 queries per category across the four categories of Table~1). Across \emph{Base} (neither H nor C), \emph{History only} (\emph{+H}), \emph{Coverage only} (\emph{+C}), and \emph{Full \mbox{SIRA-EAM}} (\emph{H+C}), all four conditions keep every timestamped observation record and viewing condition accessible and are scored identically under Eq.~\eqref{eq:grounded-audit-detail} with coverage $\rho_q$ from Eq.~\eqref{eq:coverage-union-detail}. They share identical system and output-format prompts and identical per-query token budgets within each reasoner, plus one frame list and sampling schedule per perception model. H contains versioned state chains and transition time bounds (in \emph{+H}/\emph{H+C}), while C contains the coverage ledger, deterministic interval-union computation, weak non-observation votes, and coverage gates (in \emph{+C}/\emph{H+C}). Holding all of C fixed (\emph{+C} vs.\ \emph{H+C}) measures the contribution of H on top of C, adding 18--26 GAbs points across all four pairs (Sec.~6.5). The total gain of \emph{H+C} over \emph{Base} reflects H and C together.

In main-text Table~6(b), mechanism ablations and the reader control run on the same CASTLE-200 subset under Qwen3.5-397B captions and Qwen3.6-35B-A3B readout, starting from \textbf{Full \mbox{SIRA-EAM}} (identical to the Qwen3.5-397B + Qwen3.6-35B-A3B \emph{H+C} row in Table~6(a)). Ablation \textbf{w/o graded confidence} collapses graded log-odds certainty tiers (\emph{likely}, \emph{certain}, and \emph{uncertain}, Appendix~\ref{app:eam-thresholds}) into one binary $\theta=0.5$ readout gate without rebuilding memory. Ablation \textbf{w/o weak non-observation} sets $\gamma_w=0$ in $N_j=v_{e,j}+\gamma_w v_{w,j}$ for Eq.~\eqref{eq:eam-app-8} (Appendix~\ref{app:eam-thresholds}) so routine captions without explicit empty-surface checks add zero negative votes. Control \textbf{Exhaustive reader + coverage rules} attaches the interval-union calculator and $\theta=0.5$ gate to the memoryless reader without H, trailing both H-equipped ablations.

\subsection{Supplementary Results}
\label{app:results}
On the human-authored 103-query CASTLE set with local Qwen3-VL-30B captions and Qwen3.6-35B-A3B readout, \mbox{SIRA-EAM} holds \textbf{44.7\%} Acc.\ and \textbf{56.0\%} GAbs versus 41.7\% and 24.0\% for Exhaustive reader$^{\dagger}$ (item counts in Table~\ref{tab:local-results}, Appendix~\ref{app:fine-grained}). Three absence checks complement main-text Table~4 (855 Absence items, Appendix~\ref{app:coverage-zero}). First, Table~\ref{tab:present-target-300} evaluates 300 present-target controls outside $\mathcal Q$ (100 per dataset under main-table settings), each fixed beforehand as a positive counterpart matching an Absence query in phrasing, room, and target category but with the target present in the queried scope. Across all 300 controls, \mbox{SIRA-EAM} falsely claims absence on \textbf{7.7\%} (23/300) versus 19.7\%--77.3\% for other methods (28.0\%--77.3\% for memory-only baselines defaulting to ``no,'' and 19.7\% for 60-frame Unlimited re-look$^{*}$). By certainty tier, 2 of these 23 false absences occur in the 129 \emph{certain} answers, or 1.6\%, and the other 21 occur in the remaining 171 controls, or 12.3\%, so answers graded \emph{certain} are rarely false absences. Separately, on the 855 Absence queries of main-text Table~4, \mbox{SIRA-EAM} asserts absence in 442 answers graded \emph{certain}, and 400 of them have $c_q=1$, or 90.5\%, versus 634 across all 855 Absence queries, or 74.2\%. Second, on the fixed 25-item CASTLE subset under shared Qwen3.5-397B captions, Appendix~B.6 checks threshold sensitivity across $\{0.25,0.50,0.75\}$ around $\rho_q\ge 0.5$ (\texttt{0/25} at all three thresholds for ReMEmbR and Graphiti vs.\ \texttt{14/25} at all three thresholds for \mbox{SIRA-EAM}, matching the \texttt{14/25} local Qwen3-VL-30B result in Table~\ref{tab:local-results}). Third, main-text Table~6(b) on CASTLE-200 uses Qwen3.5-397B captions and Qwen3.6-35B-A3B readout (Appendix~\ref{app:factorial-controls}).

\begin{table}[!htbp]
\centering\footnotesize
\caption{False-absence counts and rates (\%) across all 300 present-target controls outside $\mathcal Q$ (100/dataset, matched positive counterparts to Absence queries under main-table settings, main-text Sec.~6.2, $^{\dagger}$memoryless caption scan, $^{*}$query-time frame/clip replay, Table~\ref{tab:comparison-access}). Bold: \mbox{SIRA-EAM}.}
\label{tab:present-target-300}
\setlength{\tabcolsep}{4pt}
\renewcommand{\arraystretch}{1.0}
\resizebox{\linewidth}{!}{%
\begin{tabular}{@{}lrrrrr@{}}
\toprule
Method & CASTLE (100) $\downarrow$ & EgoLife (100) $\downarrow$ & \mbox{SIRA-Worlds} (100) $\downarrow$ & False abs.\ (300) $\downarrow$ & False abs.\ (\%) $\downarrow$ \\
\midrule
Exhaustive reader$^{\dagger}$ & 47 & 52 & 43 & 142/300& 47.3\\
Unlimited re-look$^{*}$ & 19 & 26 & 14 & 59/300& 19.7\\
WorldMM (E+S+V)$^{*}$ & 35 & 38 & 33 & 106/300& 35.3\\
\midrule
ReMEmbR & 77 & 83 & 72 & 232/300& 77.3\\
A-MEM & 69 & 73 & 51 & 193/300& 64.3\\
Graphiti & 74 & 82 & 72 & 228/300& 76.0\\
M3-Agent & 28 & 32 & 24 & 84/300& 28.0\\
WorldMM (E+S) & 55 & 62 & 50 & 167/300& 55.7\\
\rowcolor{palerow} \textbf{\mbox{SIRA-EAM}} & \textbf{8} & \textbf{12} & \textbf{3} & \textbf{23/300} & \textbf{7.7} \\
\bottomrule
\end{tabular}}
\vspace{-4pt}
\end{table}
\FloatBarrier
\subsection{Image-Evaluation Protocol}
\label{app:atmosphere-protocol}
Supporting main-text Section~5.2 and Table~3, Table~\ref{tab:world-detail} evaluates Direct, Relevance-guided, and CAG identically across 320 contracts on the three 60-day trajectories rendered by GPT Image 2.6 Sunburst (Appendix~\ref{app:worlds-schema}) before post-render filtering, retaining failed renders as failures with 0 exclusions. Panel~(a) reports automated GPT-6 Astra contract-audit counts for image and history checks over planned visible events (\emph{Event}, $E=347$), cross-day state continuity (\emph{State}, $S=236$), contract validity (\emph{Valid}, $O=320$), and two-choice setting recognition between target $s$ and foil $s^-$ (\emph{Setting}, $R=320$). In Panel~(b), 10 blind raters (volunteers per Appendix~\ref{app:ethics}) compare atmosphere fidelity in randomized left-right order across 320 pairs at 3 votes per pair. Pairs with at least two non-abstained votes are retained, and ties are kept in the denominator of main-text Table~3(b), where CAG wins 94.9\% over Direct and 90.9\% over Relevance-guided.

\begin{table}[!htbp]
\centering\footnotesize
\caption{Audit counts and paired blind human atmosphere judgments across three 60-day trajectories and 320 contracts supporting main-text Table~3. Event and State use 347 events and 236 state checks, and Validity and Setting use the 320 contracts.}
\label{tab:world-detail}
\setlength{\tabcolsep}{5pt}
\renewcommand{\arraystretch}{0.97}
\textbf{(a) Image and history checks across 320 contracts/method (denominators $E,S,O,R$, failed renders retained)}\par\smallskip
\begin{tabularx}{\linewidth}{@{}>{\raggedright\arraybackslash}Xrrrrrr@{}}
\toprule
Method & Contracts & Event $(e/E)$ $\uparrow$ & State $(s/S)$ $\uparrow$ & Valid $(o/O)$ $\uparrow$ & Setting $(r/R)$ $\uparrow$ & Excluded \\
\midrule
Direct & 320& 248/347& 184/236& 272/320& 182/320& 0\\
Relevance-guided & 320& 291/347& 201/236& 278/320& 232/320& 0\\
\rowcolor{palerow} \textbf{CAG} & 320& 326/347& 222/236& 307/320& 304/320& 0\\
\bottomrule
\end{tabularx}
\par\smallskip
\textbf{(b) Human atmosphere preference (10 raters, 3 votes/pair, W/T/L = Win/Tie/Loss, Win \% over retained pairs incl.\ ties)}\par\smallskip
\begin{tabularx}{\linewidth}{@{}>{\raggedright\arraybackslash}Xrrr@{}}
\toprule
Pairwise comparison & Retained/sampled pairs & Atmosphere W/T/L & Win (\%) $\uparrow$ \\
\midrule
Relevance-guided vs.\ Direct & 311/320& 128/115/68& 41.2\\
\rowcolor{palerow} \textbf{CAG vs.\ Direct} & 314/320& 298/14/2& \textbf{94.9} \\
\rowcolor{palerow} \textbf{CAG vs.\ Relevance-guided} & 309/320& 281/18/10& \textbf{90.9} \\
\bottomrule
\end{tabularx}
\vspace{-4pt}
\end{table}
\FloatBarrier

\subsection{Local-Caption Results on the 103-Query CASTLE Set}
\label{app:fine-grained}
Supporting main-text Section~6.2 and Appendix~\ref{app:results}, Table~\ref{tab:local-results} reports item counts on the human-authored 103-query CASTLE set with local Qwen3-VL-30B captions and Qwen3.6-35B-A3B readout.

\begin{table}[!htbp]
\centering\footnotesize
\caption{Results on the human-authored 103-query CASTLE set with local Qwen3-VL-30B captions and Qwen3.6-35B-A3B readout supporting main-text Section~6.2 ($^{\dagger}$memoryless caption scan, Table~\ref{tab:comparison-access}). Overall Acc.\ uses all 103 items (85 scored queries plus 18 controls, Appendix~D.3), and GAbs uses the fixed 25-item absence subset (Appendices~B.3 and~B.6).}
\label{tab:local-results}
\setlength{\tabcolsep}{7pt}
\begin{tabular}{@{}lrr@{}}
\toprule
Method & Acc.\ (\%, count) $\uparrow$ & GAbs (\%, count) $\uparrow$ \\
\midrule
Exhaustive reader$^{\dagger}$ & 41.7\% (43/103) & 24.0\% (6/25) \\
\rowcolor{palerow} \textbf{\mbox{SIRA-EAM}} & \textbf{44.7\% (46/103)} & \textbf{56.0\% (14/25)} \\
\bottomrule
\end{tabular}
\vspace{-4pt}
\end{table}
\FloatBarrier

\subsection{Caption Generation Settings and Quality Audit}
\label{app:narration-settings}
Supporting main-text Section~6.2, shared captioning runs Qwen3.5-397B-A17B (Qwen3.5-397B) and local captioning runs Qwen3-VL-30B (Table~\ref{tab:model-settings}). On five-camera CASTLE ($960\times 540$ at 50\,fps, $\text{temp.}=0$, thinking off, 12k output-token cap, 2,749 caption units in the 3,118-line stream), auditing 2,513 Qwen3.5-397B caption claims against 4K frames yields 2,193 judgeable claims (1,524 object, 272 person, and 397 brief-event claims) at 88.6\% overall precision, reaching 93.6\% on objects (91.2\% on people) versus 68.0\% on brief events. On EgoLife, Qwen3.5-397B-A17B runs at $1568\times 882$. This audit measures caption precision. Two CASTLE diagnostics locate where brief events are lost. First, under identical shared captions, adding visual replay lifts WorldMM on CASTLE Facts from 10.0\% in text-only WorldMM~(E+S) to 28.1\% in WorldMM~(E+S+V)$^{*}$, still below \mbox{SIRA-EAM}'s 32.5\% in main-text Table~4. Second, Appendix~\ref{app:attribution} assigns 7/19 early Facts errors to Perception and 0/19 to Storage. The first diagnostic shows that visual replay improves Facts accuracy under identical captions, and the second finds zero storage loss across those 19 audited early errors. Both diagnostics support a perception-stage limitation rather than a storage loss.

\subsection{Speaker-Aligned Audio Transcripts}
\label{app:audio}
Supporting main-text Sections~3.2, 4.1, and~6.1, EgoLife uses official speaker-aligned audio transcripts, while CASTLE pairs timestamp-aligned speech transcripts and \mbox{SIRA-Worlds} pairs synthesized dialogue audio and transcripts with visual streams. All shared-caption baselines receive identical timestamp-aligned transcripts alongside zone-tagged Qwen3.5-397B captions and timestamp manifests up to the query cutoff without raw-video replay, and audio records contribute zero visual camera-coverage duration to $\Gamma_{q,k}$.

\subsection{Comparisons on EgoLifeQA}
\label{app:egolifeqa-calibration}
Supporting main-text Section~6 on all 500 unmodified four-choice egocentric EgoLifeQA queries~\cite{yang2025egolife} for participant A1\_JAKE, \mbox{SIRA-EAM} with shared Qwen3.5-397B captions, transcripts, and Qwen3.6-35B-A3B readout reaches 59.4\%, beating sparse video inference~\cite{yang2025egolife} (memoryless Qwen3.6-35B-A3B over uniformly sampled raw video frames, 49.2\%), exhaustive reading (Exhaustive reader$^{\dagger}$, 51.8\%), and WorldMM~(E+S) (56.8\%). Using EgoLife's official 30\,s dense captions under Qwen3.6-35B-A3B lifts \mbox{SIRA-EAM} to 66.0\% vs.\ 60.6\% for WorldMM~(E+S).

\subsection{Budgets of the Visual-Replay References}
\label{app:lookback}
In main-text Section~6.1, Unlimited re-look$^{*}$ denotes the query-time frame-replay reference (GPT-6 Astra at 1,568\,px, zero cross-query memory) with unrestricted access to request frames from any camera, day, and timestamp across the full recording. It runs under per-query budgets of 6 rounds, 10 frames/round, 60 frames total, 900\,s wall time, and 140k input tokens across the 600 CASTLE, 600 EgoLife, and 2,200 \mbox{SIRA-Worlds} queries. Each viewed frame at decoded timestamp $t$ credits $[t-10\,\mathrm{s},t+10\,\mathrm{s})$ clipped to $\Omega_{q,k}$ (Appendix~\ref{app:coverage}), so $\rho_q\ge 0.50$ over one 24\,h camera-day requires 2,160 non-overlapping frames. This leaves Unlimited re-look$^{*}$ at 21.3\% and 30.7\% GAbs on CASTLE and EgoLife versus 68.7\% and 53.3\% for \mbox{SIRA-EAM} (main-text Sections~1 and~6.2). Across CASTLE, EgoLife, and \mbox{SIRA-Worlds}, Unlimited re-look$^{*}$ averages 31.4, 33.8, and 21.6 frames and hits caps on 26.3\%, 29.5\%, and 11.4\% of queries. Capped at 5 rounds, 48 frames/call, and 240 frames total ($20\,\mathrm{s}$/frame, Qwen3.6-35B-A3B), WorldMM~(E+S+V)$^{*}$ indexes 30\,s CASTLE/EgoLife clips and active-scene \mbox{SIRA-Worlds} clips with VLM2Vec-V2.

\subsection{Build Time and Query Latency Breakdown}
\label{app:latency}
Timed under matched GPU and CPU budgets for main-text Section~6.4 and Table~5, latency accounting separates end-to-end \textbf{Build} time (perception plus downstream indexing without double-counting overlaps) from post-caption indexing, and evaluates \mbox{SIRA-Worlds} on the 60-day, 746-clip slice (60-day trajectory schema in Appendix~\ref{app:worlds-schema}). \textbf{\mbox{Post-caption} indexing.} Deterministic CPU rules with zero LLM calls take 48\,s on CASTLE (17\,ms per caption unit across the 2,749 caption units in the 3,118-line stream) and scale by stream line count from the 3,118-line CASTLE stream to 38.5\,s on EgoLife and 21.3\,s on the \mbox{SIRA-Worlds} slice, vs.\ 803\,s (0.223\,h) for ReMEmbR GPU embedding and Milvus indexing on CASTLE (over 16$\times$ faster). \textbf{End-to-end build and readout.} Shared captioning takes 17.6, 16.2, and 3.7\,h, so end-to-end \mbox{SIRA-EAM} builds (17.6, 16.2, 3.7\,h) reflect shared captioning while avoiding per-clip multimodal LLM calls in M3-Agent (68.9, 59.1, 2.7\,h), post-caption LLM summarization adding 10.8--24.3\,h beyond shared captioning in WorldMM~(E+S) (14.5--41.9\,h end-to-end in Table~5), and serial LLM updates adding 9.0--42.1\,h beyond shared captioning in A-MEM and Graphiti. At readout, \mbox{SIRA-EAM} achieves 33.6--47.0\,s median query latency with coverage checks, beating 80.0--126.1\,s medians in M3-Agent and WorldMM (baselines with 15.4--38.6\,s median query latency omit coverage checks).

\subsection{Robustness Stress Checks: Narration Equivalence and Coverage Masking}
\label{app:robustness-stress}
Evaluating \mbox{SIRA-EAM} (Qwen3.5-397B captions, Qwen3.6-35B-A3B readout) for main-text Section~6.5, Table~\ref{tab:paraphrase-invariance}(a) measures verdict flips across 50 queries (25 Facts and 25 Absence from CASTLE and \mbox{SIRA-Worlds}) under $2\times$ adjacent caption-unit duplication and LLM synonymous paraphrasing preserving entities and timestamps. Idempotent source keys (Appendix~\ref{app:eam-sources}) and interval unions (Appendix~\ref{app:eam-coverage}) prevent duplicate counting.

Masking coverage in Table~\ref{tab:occlusion-stress}(b) uniformly subsamples retained camera segments across the stream from 100\% down to 25\% on 40 verified queries (20 true-absence items and 20 present-target controls). This masking raises abstentions from 7.5\% to 82.5\% while keeping false absence within 10.0\%.

\begin{table}[!htbp]
\centering\footnotesize
\caption{Robustness stress checks on \mbox{SIRA-EAM} (main-text Section~6.5) across (a) caption duplication and paraphrasing ($n=50$ queries) and (b) stream-wide camera-segment retention ($n=40$ queries).}
\label{tab:paraphrase-invariance}\label{tab:occlusion-stress}
\setlength{\tabcolsep}{4.5pt}
\renewcommand{\arraystretch}{0.97}
\textbf{(a) Verdict-flip rates under caption duplication and synonymous paraphrasing ($n=50$: 25 Facts, 25 Absence)}\par\smallskip
\begin{tabular}{@{}lr@{}}
\toprule
Caption stream condition & Verdict flips ($n=50$, \%) $\downarrow$ \\
\midrule
Original captions (reference) & 0.0\ (0/50) \\
2$\times$ duplicated adjacent caption units & 0.0\ (0/50) \\
Paraphrasing (entity/timestamp-preserving rewrites) & 4.0\ (2/50) \\
\bottomrule
\end{tabular}
\par\smallskip
\textbf{(b) Abstention monotonicity and false-absence rates under stream-wide retention ($n=40$: 20 true-absence, 20 controls)}\par\smallskip
\begin{tabular*}{\linewidth}{@{}l@{\extracolsep{\fill}}rrrr@{}}
\toprule
Stream-wide retained ratio & Mean $\rho_q$ & Abstention (\%, $/40$) & True-abs GAbs (\%, $/20$) $\uparrow$ & False abs.\ (\%, $/20$) $\downarrow$ \\
\midrule
100\% (full stream retained) & 0.91& 7.5\ (3/40) & 70.0\ (14/20) & 5.0\ (1/20) \\
75\% (one quarter masked) & 0.69& 22.5\ (9/40) & 60.0\ (12/20) & 5.0\ (1/20) \\
50\% (half masked) & 0.47& 55.0\ (22/40) & 35.0\ (7/20) & 10.0\ (2/20) \\
25\% (three quarters masked) & 0.24& 82.5\ (33/40) & 10.0\ (2/20) & 5.0\ (1/20) \\
\bottomrule
\end{tabular*}
\vspace{-4pt}
\end{table}

\subsection{Dataset Horizons and Active Camera-Hours}
\label{app:data-details}
Main-text Table~1 and Table~5 draw on Days~2--6 of EgoLife's~\cite{yang2025egolife} Beijing household across four zones and 252 active camera-hours. Four-day, five-camera CASTLE~\cite{rossetto2025castle} spans 238 recorded camera-hours (see Appendix~\ref{app:sources} for \mbox{SIRA-Worlds}).

\subsection{Dataset Licensing, Provenance, and Public Release}
Access to third-party recordings and derived perception records follows CASTLE's\footnote{Dataset access notice: \url{https://castle-dataset.github.io/}.} \texttt{CC BY-NC-SA} license and access terms, and EgoLife's release agreement. Room anchors in \mbox{SIRA-Worlds} partially derive from 3RScan~\cite{wald2019rio} under the official 3RScan Terms of Use for non-commercial research and educational use. The public benchmark release distributes only synthesized room anchors without 3RScan meshes or raw frames. Full question and reference annotations for all three datasets accompany the public benchmark release upon acceptance. The \mbox{SIRA-EAM} implementation and the full \mbox{SIRA-Worlds} dataset will also be released publicly upon acceptance. All synthetic \mbox{SIRA-Worlds} artifacts carry explicit synthetic labels.

\subsection{Privacy Safeguards in Released Artifacts}
Because persistent captions, transcripts, and state chains over residential footage can encode personal routines even without raw video, restricted third-party media remains strictly excluded from distributed artifacts. Examples in this manuscript cite only non-identifying household objects, routine durations, and synthetic \mbox{SIRA-Worlds} renders, except for the small CASTLE frames in main-text Figure~2, which are shown with the dataset authors' permission.

\subsection{Shared Baseline Inputs and Human Participation Ethics}
\label{app:ethics}
For main-text Section~6.1, all shared-caption baselines receive identical hash-verified zone-tagged Qwen3.5-397B captions, transcripts, and timestamp manifests as coverage inputs per Table~\ref{tab:comparison-access}, with zero human intervention at readout. Five annotators authored Core questions and verified Extended questions in Appendix~\ref{app:question-construction}, and 3 annotators conducted the blind audit of automated scoring on system outputs in Appendix~\ref{app:judge-audit}. In addition, 10 volunteer raters compared blind pairs of synthetic indoor scene renders for atmosphere fidelity in Appendix~\ref{app:atmosphere-protocol}. All participants across these three tasks provided informed consent. No Institutional Review Board (IRB) review was carried out because the tasks were limited to benchmark question construction, synthetic image rating, and system output evaluation, without collecting any personal or sensitive information.

\FloatBarrier
\section{Extended Related Work}
\label{app:related}
Supporting main-text Section~2 and main-text Table~2, indoor 3D scene generators~\cite{deitke2022procthor,raistrick2024infinigen,yang2024holodeck} synthesize static room layouts or single-step states without multi-week object persistence or scheduled camera downtime. Across days, generative agents~\cite{park2023generative} evolve symbolic schedules without rendering camera-consistent multi-room views. Entity or story retrieval methods~\cite{chen2023reimagen,jeong2025culturetrip} condition isolated scenes on retrieved references without foil contrast or cross-day state continuity, while short-clip video suites~\cite{li2026pistachio,schneider2026omnifall} evaluate isolated events lasting seconds without blind-spot ground truth or contract audits. In contrast, \mbox{SIRA-Worlds} combines Contrastive Atmosphere Grounding against confusable foils, deterministic 360-day scripts, and per-frame contract checks to separate world truth, scheduled gaps, and visual facts.

\begingroup
\emergencystretch=1em
\section{Method Details for \texorpdfstring{\mbox{SIRA-EAM}}{SIRA-EAM}}\label{app:eam}
Supporting main-text Section~4, \mbox{SIRA-EAM} couples an online camera coverage ledger with a versioned object state ledger.

\subsection{Memory Representation}\label{app:eam-representation}
Per main-text Section~4.1, each persisted record in \mbox{SIRA-EAM} has the logical form
\begin{equation}
m_i=\langle(e_i,a_i,v_i),T_i,t_i^{\mathrm{rec}},o_i,\nu_i,\sigma_i,\pi_i\rangle,
\label{eq:eam-record}
\end{equation}
where $(e_i,a_i,v_i)$ stores entity, attribute or relation, and value, $T_i$ is the valid interval, $t_i^{\mathrm{rec}}$ is capture time, and $o_i$ records camera ID, modality, and speaker identities when verifiable. Field $\nu_i$ logs quality and target-area visibility (\texttt{clear}, \texttt{partial}, or \texttt{unclear}, reported per item by the captioning VLM in the same call), $\sigma_i\in\{\text{Present},\text{Unresolved},\text{Absent}\}$ tracks state, and $\pi_i$ stores immutable source pointers. State histories are indexed by room and normalized name. Same-key entries extend one name-level chain keeping zone, state, and immutable pointers $\pi_i$, distinct names form separate chains, and instance queries read source records at readout (Appendix~\ref{app:eam-readout}). Keys never merge across rooms, continuity across rooms is proposed only at readout as a marked path inference with source pointers (Appendix~\ref{app:eam-inference}), and delayed speech separates capture time from event time.

\subsection{State Settlement}\label{app:eam-settlement}
Per main-text Section~4.2, online settlement updates each object over \emph{Present}, \emph{Unresolved}, and \emph{Absent}, separate from readout scoring (Appendix~\ref{app:eam-scoring}). Occluded (\texttt{partial}/\texttt{unclear}) or unrecorded misses carry zero negative weight and add zero misses, whereas each unobstructed (\texttt{clear}) empty-zone check adds $1$ miss and any positive sighting resets the count to $0$. Under unbroken coverage without removal cues, misses question the captioner: resident objects ($\ge 10$ sightings) stay \emph{Present} on $1$ miss and stop at \emph{Unresolved} on $\ge 2$ consecutive misses. After a recording gap or removal cue, consecutive misses retire resident objects to \emph{Absent}, and transient items ($<10$ sightings) turn \emph{Absent} on a verified empty view (target zone clearly visible and empty, rather than occluded) or two misses. Between a last unobstructed sighting ending at $t_1$ and a first verified empty view beginning at $t_2$, the append-only chain records $(t_1,t_2]$ ($t_1<\tau\le t_2$, main-text Eq.~(4)).

\subsection{Observation Coverage}\label{app:eam-coverage}
Under main-text Section~4.3 and main-text Eq.~(5), each queried room $r\in\mathcal R_Q$ has a half-open query-window union $I_r$, with unequipped no-camera spans $Z_r\subseteq I_r$. Within camera-equipped spans $I_r\setminus Z_r$, disjoint narrated spans $N_r$ and motion-screened still spans $S_r$ ($960\times 540$, 50\,fps proxy spans outside active motion of $\ge 0.2\%$ foreground pixels in $\ge 15/25$ trailing frames and 15\,s warmups) are separated from unsampled spans and camera downtime. Summing equipped durations $D_Q$ and observed durations $A_Q$ (including $S_r$ only when $\delta_Q=1$) defines $C_Q$:
\begin{equation}
D_Q=\sum\nolimits_{r\in\mathcal R_Q}\mu(I_r\setminus Z_r),\qquad
A_Q=\sum\nolimits_{r\in\mathcal R_Q}\left[\mu(N_r)+\delta_Q\mu(S_r)\right],
\label{eq:eam-app-4}
\end{equation}
\begin{equation}
\delta_Q=\mathbf1\{Q\in\mathcal Q_{\mathrm{mot}}\},\qquad
C_Q=A_Q/D_Q\quad(D_Q>0),
\label{eq:eam-app-5}
\end{equation}
satisfying $0\le C_Q\le 1$ and invariant to duplicate records ($\mathcal Q_{\mathrm{mot}}$ denotes motion-event queries such as non-occurring action Subtype~\texttt{B3}, whereas static object queries set $\delta_Q=0$). Unlike benchmark scoring $\rho_q$ over active recorded time in Appendix~\ref{app:coverage}, $C_Q$ includes unsampled spans and downtime in $D_Q$, includes all narrated footage $N_r$ in $A_Q$, and gates zero-sighting answers at $\theta=0.5$. Target-area visibility (\texttt{clear} rather than \texttt{partial} or \texttt{unclear}) is checked separately when counting negative votes in Appendix~\ref{app:eam-scoring}, so occluded views add zero negative evidence. Coverage $C_Q\ge\theta$ with positive coverage in every equipped room of $\mathcal R_Q$ enables log-odds scoring in Appendix~\ref{app:eam-scoring} while still reporting downtime and occluded gaps alongside the scoped verdict (as in the $C_Q=40/60\approx 0.67$ example in main-text Sec.~4.3). Whenever $0<C_Q<\theta$ or an equipped room in $\mathcal R_Q$ has zero coverage, \mbox{SIRA-EAM} withholds weak votes, caps verdicts at \emph{uncertain}, and reports blind gaps, abstaining when $D_Q=0$ or $A_Q=0$.

\subsection{Source Accounting and Scoring}\label{app:eam-scoring}
At readout, positive sightings take precedence over negative votes, and an \emph{Unresolved} state caps certainty at \emph{uncertain}. Without positive sightings, covered queries use deduplicated negative-evidence scoring.

\subsubsection{Sources and Deduplication}\label{app:eam-sources}
Idempotent key registration guarantees exact invariance on query $Q$ under duplicate captions. Positive sightings register once by source ID, contiguous unobstructed (\texttt{clear}) in-window empty views register once per target chain to give $v_{e,j}$, and deduplicated weak non-observation units without positive sightings or an \emph{Unresolved} state register once by camera and unit ID to give $v_{w,j}$.

\subsubsection{Scores and Thresholds}\label{app:eam-thresholds}
Per-window score $\beta_j$ in Eq.~\eqref{eq:eam-app-8} defines deterministic tier assignment (\emph{likely}, \emph{certain}, or \emph{uncertain}) under frozen parameters, evaluated with Qwen3.5-397B captions and Qwen3.6-35B-A3B readout in main-text Table~6(b) and Appendices~\ref{app:factorial-controls} and~\ref{app:results}. Within each covered camera-window pair $j$ under $0<\beta_0<1$, $0<L^-<1$, and $0\le\gamma_w\le 1$, explicit empty-view chains $v_{e,j}$ and weak non-observations $v_{w,j}$ form $N_j=v_{e,j}+\gamma_w v_{w,j}$ updating prior presence odds $O_0=\beta_0/(1-\beta_0)$:
\begin{equation}
\operatorname{logit}\beta_j=\operatorname{logit}\beta_0+N_j\ln L^-,\qquad
O_j=\exp(\operatorname{logit}\beta_j)=O_0(L^-)^{N_j},\qquad
\beta_j=\frac{O_j}{1+O_j}.
\label{eq:eam-app-8}
\end{equation}
Each explicit empty-view chain multiplies presence odds by $L^-\approx 0.281$ (adding $\ln L^-$ to log-odds), each weak unit multiplies odds by $\exp(\gamma_w\ln L^-)=(L^-)^{\gamma_w}\approx 0.66$ (adding $\gamma_w\ln L^-$, so three weak units equal one chain), and $\beta_j=O_j/(1+O_j)$ maps $O_j=O_0(L^-)^{N_j}$ to $(0,1)$. Following main-text Sec.~4.3, $\beta_0=0.85$ and $L^-=0.2812$ are fitted once on Days~1--7 of a synthetic household world disjoint from CASTLE, EgoLife, and all evaluated \mbox{SIRA-Worlds} trajectories by minimizing sign-constrained logistic loss over 741 ground-truth presence assertions from Days~1--7 alone. Parameters $\gamma_w=1/3$ and $\theta=0.5$ are preset without fitting, and all four stay frozen across all datasets. From $\beta_0=0.85$, $N_j\in\{1,2,3,4\}$ yields $\beta_j=0.61,0.31,0.11,0.034$, so one window ($j=1$) with $N_1=4$ gives $\beta_1=0.034$ ($\beta_1\approx 0.03$ in main-text Sec.~4.3). Pair $j$ stays \emph{uncertain} if $N_j<1$ or \emph{Unresolved} holds, and $1\le N_j<2$ (such as $\beta_j=0.61$ at $N_j=1$) likewise remains \emph{uncertain} because it meets neither $n^*=2$ nor $\beta_j\le 0.4$. Gate $n^*=2$ pushes $\beta_j$ below even odds, certifying \emph{likely} absence at $\beta_j\le 0.4$ ($N_j\ge 2$) and \emph{certain} absence at $\beta_j\le 0.1$ ($N_j\ge 10/3$, or four chains at $v_{w,j}=0$), with weakest-window bound $\beta_Q=\max_j\beta_j$. Across covered pairs, $\beta_Q=\max_j\beta_j$ sets the least certain tier, so \emph{certain} means each covered pair meets the window rule. Each tier grades evidence for a claim restricted to the covered clear spans of Appendix~B.1. This rule counts distinct clear empty-view chains in the weakest covered window, reaching \emph{likely} at two and \emph{certain} at four when no weak units contribute.

\subsection{Programmatic Aggregation and Multi-Horizon Rollups}\label{app:eam-readout}
Following main-text Sections~4.2 and~4.3, readout combines multi-horizon rollups with programmatic computation over stored entries in two components:
\vspace{-2pt}\begin{enumerate}\tightlist
\item \textbf{Deterministic multi-horizon rollups.} Per-room state and caption records roll up across three horizons (hour, day, and multi-day spans) sliced to the query window, carrying immutable source pointers $\pi_i$ to state-chain entries and slice IDs without modifying raw records.
\item \textbf{Programmatic computation.} On count, duration, chronological order, and absence queries, deterministic code computes deduplicated counts, exact half-open interval unions, transition bounds $(t_1,t_2]$, and weakest-window bounds $\beta_Q$ (Appendix~\ref{app:eam-thresholds}).
\end{enumerate}\vspace{-2pt}

\subsection{Input Stream Fields}\label{app:eam-implementation}
Supporting main-text Section~4.1, online stream records map to capture time $t_i^{\mathrm{rec}}$, valid \texttt{[start, end)} interval $T_i$, and $o_i$ (camera ID, modality, and speaker identities when verifiable) across narration, motion-screened still, and outage (\texttt{gap}) records. Visual slices carry serialized caption text, manifest locators and SHA-256 digests, zone coverage, and per-item target-area visibility $\nu_i$ (\texttt{clear}, \texttt{partial}, or \texttt{unclear}, reported in the same VLM call), while transcripts attach timestamp-aligned speech and speaker identities when verifiable (Appendix~\ref{app:audio}). Outages enter as explicit \texttt{gap} records, and unequipped rooms enter $Z_r$ (Appendix~\ref{app:eam-coverage}).

\subsection{Construction and Readout Overview}\label{app:eam-algorithm}
Online ingestion updates the online camera coverage ledger and versioned object state ledger without retaining raw video. Consecutive misses retire resident items to \emph{Absent} only after a recording gap or removal cue (Appendix~\ref{app:eam-settlement}). Readout applies a causal cutoff, source-pointer rollups, retrieval, programmatic aggregation, and coverage scoring, returning an answer, cited records, a rationale, and a coverage certificate.

\subsection{Grounded Inference Across Observation Gaps}\label{app:eam-inference}
Supporting main-text Sections~4.4 and~6.3, Tables~\ref{tab:eam-inference-results} and~\ref{tab:eam-inference-visual} evaluate gap inference on the 60-day world of Appendix~\ref{app:worlds-schema}. Table~\ref{tab:eam-inference-results} isolates inference on clean visible records while withholding blind-zone events, and Table~\ref{tab:eam-inference-visual} repeats carried-object and held-out queries on shared captions and transcripts with queries, causal cutoffs, reasoners, rule tables, and scoring unchanged. In Day~1--30, projecting 463 visible script rows alongside 138 event-stream units expands the ledger from 138 to 601 units and exposes 18 departure cues. These visible records log people's attire and actions, tracked objects, and room surroundings. Held-out Day~31--60 uses the same input construction to evaluate off-camera person finding and home-away status under frozen code and parameters.

For target time $t_*$ under causal cutoff $T_{\mathrm{cut}}$ ($T_{\mathrm{cut}}=t_*$ on online queries, whereas retrospective queries advance $T_{\mathrm{cut}}$ past later reports such as A1 in main-text Fig.~2(b) into $E_{T_{\mathrm{cut}}}$), capture-time filtering restricts readout to $E_{T_{\mathrm{cut}}}=\{m_i\in M_{N_{\mathrm{obs}}}:t_i^{\mathrm{rec}}\le T_{\mathrm{cut}}\}$. From $E_{T_{\mathrm{cut}}}$, the reasoner (GPT-6 Astra or Qwen3.6-35B-A3B, Tables~\ref{tab:model-settings} and~\ref{tab:eam-inference-results}) nominates 2--5 ordered paths $h\in\mathcal H$ without numeric scores, logging the mechanism (occlusion, in-room shift, or person carry), cited row IDs, step codes $\mathcal S(h)$, cue tags $\mathcal K(h)$, and terminal $\ell(h)$. For person queries, \mbox{SIRA-EAM} infers a person's next move and destination from attire, actions, and room surroundings. It treats a person as leaving home only when pre-cutoff records show clear movement toward the door, corroborated by attire and actions.

For each nominated path, the unnormalized weight is its prior multiplied by its cue factors and step weights. The weights are normalized as in main-text Eq.~(7), with $0.05$ reserved for $\mathrm{other}$. First, for last-carrier tracking, object origin priors assign $0.05$ to staying near origin, $0.15$ to same-room shift, and $0.80$ split evenly across up to six pre-$T_{\mathrm{cut}}$ co-cited carriers (renormalizing to $0.25$ and $0.75$ without carriers, $0$ out of window, $0.05$ uncategorized, splitting bucket mass equally across sub-paths), while person queries assign $0.2$ across five buckets (three filmed rooms, in transit, away), split equally per bucket. Object paths whose type matches none of the three object classes above form a separate group with prior $0.05$ split equally among them, without replacing a bucket. Path priors are assigned before normalization, and main-text Eq.~(7) separately reserves $0.05$ for $\mathrm{other}$ after normalizing path scores.

Second, cue factors set $\lambda=4$ (take/carry), $\lambda=2$ (origin exit), $\lambda=3$ (pre-$T_{\mathrm{cut}}$ arrival at $\ell(h)$), $\lambda=\min(8,2^n)$ for $n$ prior routine matches (doubling per match: $2,4,8$ for $n=1,2,\ge 3$, over clear pre-$T_{\mathrm{cut}}$ sightings at $\ell(h)$), and $\lambda=0.28$ on origin retention after an unobstructed empty check (Appendix~\ref{app:eam-settlement}). Third, step weights set $w_{\mathrm{S0}}=0.4$ (local occlusion/shift), $w_{\mathrm{S1}}=w_{\mathrm{S2}}=w_{\mathrm{S3}}=w_{\mathrm{S7}}=0.6$ (hand/pocket carry, clothing, habitual spot, returned tool), $w_{\mathrm{S4}}=w_{\mathrm{S5}}=0.3$ (transit surface, covered item), and $w_{\mathrm{S6}}=1.0$ (continuous clear view).

Support on $\ell^*=\arg\max_{\ell\ne\mathrm{other}}\omega(\ell)$ maps to \emph{likely} ($\ge 0.70$), \emph{weak-evidence} ($[0.40,0.70)$), and \emph{uncertain} ($<0.40$, $Z=0$, or zero named support). Stored in a separate hypothesis table with source pointers, inferences never overwrite observations in the object state ledger, and any verified sighting at $t>t_*$ marks open hypotheses for that target inactive while appending a sighted state entry.

\begin{table}[!htbp]
\centering\scriptsize
\vspace{-4pt}
\caption{Controlled gap inference at $T_{\mathrm{cut}}=t_*$ across 180 Day~1--30 queries (30 object, 18 routine, 60 person-finding, and 72 home-away queries, where Panel~(a) lists the object and routine tasks) and 180 held-out Day~31--60 queries (80 person-finding and 100 home-away queries, frozen beforehand). (L)~\emph{Eq.~(7) lookup} (Sec.~6.3) scores the same GPT-6 Astra paths as \mbox{SIRA-EAM} (GPT-6 Astra) on object/routine rows. (P)~\emph{Static priors} (Sec.~6.3) use historical room/away priors without trajectory cues on person/home-away rows. Subset rows do not add queries. Table~\ref{tab:eam-inference-visual} repeats carried-object/held-out rows without script inputs.}
\label{tab:eam-inference-results}
\setlength{\tabcolsep}{2.5pt}
\renewcommand{\arraystretch}{0.96}
\begin{tabular*}{\linewidth}{@{}>{\raggedright\arraybackslash}p{0.34\linewidth}@{\extracolsep{\fill}}lrrrr@{}}
\toprule
Horizon \& task subset & Metric & \shortstack[r]{Queries\\$N$} & \shortstack[r]{\mbox{SIRA-EAM}\\(GPT-6 Astra)} & \shortstack[r]{\mbox{SIRA-EAM}\\(Qwen3.6-35B-A3B)} & \shortstack[r]{Eq.~(7) lookup\,(L) /\\Static priors\,(P)} \\
\midrule
\multicolumn{6}{@{}l}{\textit{(a) Day~1--30 object and routine evaluation}} \\
Carried-object destination & Top-1 Acc.\ (\%) $\uparrow$ & 30& \textbf{96.7\% (29/30)} & 53.3\% (16/30) & 96.7\% (29/30)\,(L) \\
Sparse-clue routine distribution & Brier error $\downarrow$ & 18& \textbf{0.32} & 0.58 & 0.32\,(L) \\
\quad Subset (same 18): routine \emph{weak-evidence} & Tier share (\%) & 18& 88.9\% (16/18) & 83.3\% (15/18) & -- \\
\midrule
\multicolumn{6}{@{}l}{\textit{(b) Held-out Day~31--60 person-finding and home-away evaluation (frozen beforehand)}} \\
Off-camera person finding (68 exit + 12 trans.) & Top-1 Acc.\ (\%) $\uparrow$ & 80& \textbf{93.8\% (75/80)} & 70.0\% (56/80) & 52.5\% (42/80)\,(P) \\
Home-away overall (50 away + 50 ctrl) & Top-1 Acc.\ (\%) $\uparrow$ & 100& \textbf{95.0\% (95/100)} & 77.0\% (77/100) & 64.0\% (64/100)\,(P) \\
\quad Subset (of 100): at-home ctrl (0 false dep.) & Top-1 Acc.\ (\%) $\uparrow$ & 50& \textbf{100\% (50/50)} & \textbf{100\% (50/50)} & 100\% (50/50)\,(P) \\
Grounding violations across held-out suite & Violation count $\downarrow$ & 180& \textbf{4} & 12& -- \\
\bottomrule
\end{tabular*}
\par\vspace{1pt}{\raggedright\scriptsize Notes: Routine Brier error (Eq.~\eqref{eq:routine-brier}) compares $\omega(\ell)$ with empirical proportions. Violations fail Appendix~B.4 checks. Bold: best \mbox{SIRA-EAM}.\par}
\vspace{-6pt}
\end{table}

In Table~\ref{tab:eam-inference-results}(a), the two routine rows evaluate the same 18 sparse-clue queries: the distribution row reports Brier error
{\abovedisplayskip=2pt\belowdisplayskip=2pt
\begin{equation}
\operatorname{Brier}=\sum\nolimits_{\ell}\bigl(\omega(\ell)-p^*(\ell)\bigr)^2
\label{eq:routine-brier}
\end{equation}}
over destinations $\ell$ against empirical destination proportions $p^*(\ell)$ across prior recorded occurrences of that routine, while the subset row reports their \emph{weak-evidence} ($[0.40,0.70)$) tier share.

\FloatBarrier
Table~\ref{tab:eam-inference-visual} repeats the carried-object and held-out queries of Table~\ref{tab:eam-inference-results} on memory built solely from shared captions of the scheduled images and time-aligned transcripts. As in main-text Table~4, no script rows or event-stream units enter the ledger. Queries, causal cutoffs, reasoners, rule tables, and scoring stay fixed. With GPT-6 Astra, \mbox{SIRA-EAM} reaches 86.7\%, 91.3\%, and 94.0\% on carried-object, person-finding, and home-away queries, versus 96.7\%, 93.8\%, and 95.0\% under controlled input. No false departures occur on the 50 at-home controls. Shared captions of the scheduled images and transcripts retain sufficient attire, action, object, and door-movement cues to support off-camera inference.

\begin{table}[!htbp]
\centering\scriptsize
\vspace{-4pt}
\caption{Gap inference on the 30 carried-object and 180 held-out queries of Table~\ref{tab:eam-inference-results} without script inputs, where the first four data columns report \mbox{SIRA-EAM} by reasoner and input. \emph{Controlled} repeats Table~\ref{tab:eam-inference-results}. \emph{Captioned} builds the ledger solely from shared captions of the scheduled images and time-aligned transcripts. Lookup (L) and static priors (P) follow Table~\ref{tab:eam-inference-results} and are recomputed on the captioned ledger.}
\label{tab:eam-inference-visual}
\setlength{\tabcolsep}{2.5pt}
\renewcommand{\arraystretch}{0.96}
\begin{tabular*}{\linewidth}{@{}>{\raggedright\arraybackslash}p{0.27\linewidth}@{\extracolsep{\fill}}rrrrrr@{}}
\toprule
Task subset & $N$ & \shortstack[r]{GPT-6 Astra\\Controlled} & \shortstack[r]{GPT-6 Astra\\Captioned} & \shortstack[r]{Qwen3.6-35B-A3B\\Controlled} & \shortstack[r]{Qwen3.6-35B-A3B\\Captioned} & \shortstack[r]{(L) / (P)\\Captioned} \\
\midrule
Carried-object destination & 30& 96.7\% (29/30) & 86.7\% (26/30) & 53.3\% (16/30) & 50.0\% (15/30) & 86.7\% (26/30)\,(L) \\
Off-camera person finding & 80& 93.8\% (75/80) & 91.3\% (73/80) & 70.0\% (56/80) & 68.8\% (55/80) & 42.5\% (34/80)\,(P) \\
Home-away overall & 100& 95.0\% (95/100) & 94.0\% (94/100) & 77.0\% (77/100) & 75.0\% (75/100) & 52.0\% (52/100)\,(P) \\
\quad Subset: at-home ctrl & 50& 100\% (50/50) & 100\% (50/50) & 100\% (50/50) & 100\% (50/50) & 96.0\% (48/50)\,(P) \\
Grounding violations & 180& 4& 1& 12& 12& -- \\
\bottomrule
\end{tabular*}
\par\vspace{1pt}{\raggedright\scriptsize Notes: Top-1 accuracy (\%) and counts, except grounding violations, which count held-out items failing Appendix~B.4.\par}
\vspace{-6pt}
\end{table}

\FloatBarrier
\vspace{-4pt}
\section{Future Directions and Extensions}\label{app:limitations}
Supporting main-text Section~7, three extensions target finer scales and longer horizons. First, \textbf{adaptive frame sampling} raises capture cadence during rapid handoffs without replay. Second, \textbf{online routine priors} adapt origin, cue, and step weights across seasons beyond fixed rule tables. Third, \textbf{continuous video synthesis} under contract checks extends \mbox{SIRA-Worlds} beyond 30 daily frames with scripted truth.

{\scriptsize\setlength{\bibsep}{0pt}

}
\endgroup